\pdfoutput=1
\RequirePackage{fix-cm}
\documentclass[10pt,twocolumn,letterpaper]{article}
\usepackage{preprint}
\usepackage{microtype}
\usepackage[T1,OT1]{fontenc}
\DeclareMathSizes{7.2bp}{7.2bp}{5bp}{5bp}
\definecolor{methodNanoRelive}{HTML}{EB6834}
\usepackage{needspace}
\usepackage{placeins}
\usepackage{multirow}
\usepackage{pifont,colortbl,array}
\definecolor{linkblue}{rgb}{0.21,0.49,0.74}
\usepackage[pagebackref,breaklinks,colorlinks,allcolors=linkblue]{hyperref}
\newcommand{\papertitle}{NanoRelive: Interactive Video Replay in Real Time}
\newcommand{\authornames}{Yue Chen, Xingyu Chen, Kaicheng Yu, Gerard Pons-Moll, Yuliang Xiu}
\author{%
  Yue Chen\textsuperscript{1,2}\quad
  Xingyu Chen\textsuperscript{1,2}\quad
  Kaicheng Yu\textsuperscript{2,5}\quad
  Gerard Pons-Moll\textsuperscript{3,4}\quad
  Yuliang Xiu\textsuperscript{2$\dagger$}\\[5pt]
  \normalsize\fontencoding{T1}\selectfont
  \textsuperscript{1}Zhejiang Univ.\hspace{.75em}%
  \textsuperscript{2}Westlake Univ.\hspace{.75em}%
  \textsuperscript{3}Univ. of T\"ubingen, T\"ubingen AI Center\hspace{.75em}%
  \textsuperscript{4}MPI\hspace{.75em}%
  \textsuperscript{5}WMC\quad
  $^{\dagger}$Corresponding Author}

\hypersetup{pdftitle={\papertitle},pdfauthor={\authornames}}
\title{\papertitle}
\date{}
\DeclareCaptionFont{ctUniform}{\normalfont\rmfamily\fontsize{7.2bp}{8.64bp}\selectfont}
\begin{document}
\maketitle

\begingroup
\setlength{\parskip}{0pt}
\renewcommand{\endabstract}{\par}
\begin{abstract}
Interacting with a captured video requires faithful visual feedback as users change the camera, revisit moments, and edit objects. We present NanoRelive, a framework for real-time video replay across diverse real-world scenes. Our key insight is to store the world in an editable scene proxy and compact scene tokens, making high-fidelity replay a lightweight refinement task after each interaction. A shared scene builder predicts geometry, constructs a Gaussian proxy analytically, and aggregates source observations into compact scene tokens. These tokens provide global context in fewer tokens, while the rendered proxy guides one-step synthesis. Joint image and geometry supervision adapts the shared representation for generation while preserving geometric capabilities. Editing the Gaussian proxy provides object control through the same refinement interface. Across static and dynamic tasks, NanoRelive synthesizes novel views at 43 FPS, with 20.9$\times$ the rendering throughput and 43\% less peak GPU memory than InSpatio 1.5.
Code and demo are available at {\hypersetup{urlcolor=projectlink}\href{https://fanegg.github.io/nanorelive-page/}{\normalfont\ttfamily\small https://fanegg.github.io/nanorelive-page}}.%

\end{abstract}
\par
\endgroup

\section{\texorpdfstring{\kern-.25em}{}Introduction}
\label{sec:introduction}
A video records an event from a particular camera path. After capture, viewers and creators may want to \textbf{reshoot} the event from another angle, \textbf{replay} a selected moment, or \textbf{edit} objects within the scene. Interactive replay would turn these recordings into playable worlds for filmmaking and immersive exploration. This requires high-quality views across diverse real-world videos, with fidelity to both the captured scene and the requested edits. Users need visual feedback fast enough to guide each operation, with GPU requirements low enough for practical use.

\begin{table}[t]
\centering
\begingroup
\normalfont\rmfamily\fontsize{7.2bp}{8.64bp}\selectfont
\microtypesetup{expansion=false}
\definecolor{ctGreen}{HTML}{629987}
\definecolor{ctBlue}{HTML}{6A9BCC}
\definecolor{ctGray}{HTML}{73726C}
\definecolor{ctGap}{HTML}{F3EEEC}
\newcommand{\ctYes}{\textcolor{green!45!black}{\fontsize{7.2bp}{8.64bp}\selectfont\ensuremath{\checkmark}}}
\newcommand{\ctNo}{\textcolor{black}{\fontsize{7.2bp}{8.64bp}\selectfont\ensuremath{\times}}}
\DeclareRobustCommand{\ctLegendYes}{\begingroup\setbox0=\hbox{\ding{51}}\makebox[\wd0][c]{\ensuremath{\checkmark}}\endgroup}
\DeclareRobustCommand{\ctLegendNo}{\begingroup\setbox0=\hbox{\ding{55}}\makebox[\wd0][c]{\ensuremath{\times}}\endgroup}
\newcommand{\ctNA}{\textcolor{black!55}{\fontsize{7.2bp}{8.64bp}\selectfont---}}
\newcommand{\ctHead}[1]{\makebox[0pt][c]{\shortstack[c]{#1}}}
\DeclareRobustCommand{\ctCamera}{\raisebox{-1.6bp}{\includegraphics[width=9bp,height=9bp]{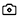}}}
\DeclareRobustCommand{\ctTime}{\raisebox{-1.6bp}{\includegraphics[width=9bp,height=9bp]{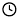}}}
\DeclareRobustCommand{\ctObject}{\raisebox{-1.6bp}{\includegraphics[width=9bp,height=9bp]{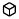}}}
\newcommand{\ctGrid}[4]{\parbox[c][26.5bp][c]{#1}{\centering\setlength{\unitlength}{1bp}\begin{picture}(0,26.5)\put(0,20.5){\makebox[0pt][c]{#2}}\put(0,12){\makebox[0pt][c]{#3}}\put(0,3.5){\makebox[0pt][c]{#4}}\end{picture}}}
\newcommand{\ctTwoCols}[2]{\makebox[12.5pt][c]{#1}\hspace{0.8pt}\makebox[15pt][c]{#2}}
\newcommand{\ctControlCols}[3]{\makebox[10.5pt][c]{#1}\hspace{0.8pt}\makebox[10.5pt][c]{#2}\hspace{0.8pt}\makebox[10.5pt][c]{#3}}
\newcommand{\ctInteractionCols}[3]{\makebox[23.5pt][c]{#1}\hspace{0.8pt}\makebox[17pt][c]{#2}\hspace{0.8pt}\makebox[23.5pt][c]{#3}}
\newcolumntype{Q}[1]{>{\centering\arraybackslash}m{#1}}
\captionsetup{font=small,labelfont=normalfont,textfont=normalfont,position=top,skip=3pt,singlelinecheck=true}
\caption{\textbf{Taxonomy of approaches toward playable worlds.} NanoRelive makes diverse videos interactive in real time, with high fidelity and low GPU memory. \ctLegendYes: supported; \ctLegendNo: unsupported; ---: undisclosed. 3D: geometry; Gen.: generative rendering; Low VRAM: full-pipeline peak $\leq$24\,GiB. \mbox{\ctCamera\ camera}, \mbox{\ctTime\ recorded time}, \mbox{\ctObject\ object}.}
\label{tab:replay-capabilities}
\setlength{\tabcolsep}{0.4pt}
\setlength{\arrayrulewidth}{0.4pt}
\setlength{\aboverulesep}{1.25bp}
\setlength{\belowrulesep}{1.5bp}
\renewcommand{\arraystretch}{1.05}
\begin{tabular}{@{}>{\raggedright\arraybackslash}m{64.5pt}Q{22pt}|Q{18pt}|Q{12.5pt}Q{15pt}|Q{10.5pt}Q{10.5pt}Q{10.5pt}|Q{23.5pt}Q{17pt}Q{23.5pt}@{}}
\toprule
\multicolumn{1}{@{}>{\centering\arraybackslash}m{64.5pt}}{\ctGrid{64.5pt}{}{\textbf{Method}}{}}
& \parbox[c][26.5bp][c]{22pt}{\centering\setlength{\unitlength}{1bp}\begin{picture}(0,26.5)\put(0,16.25){\makebox[0pt][c]{\textbf{Open}}}\put(0,7.75){\makebox[0pt][c]{\textbf{Source}}}\end{picture}}
& \ctGrid{18pt}{\textbf{Input}}{Real}{video}
& \multicolumn{2}{>{\centering\arraybackslash}m{28.3pt}|}{\ctGrid{28.3pt}{\textbf{Output}}{}{\ctTwoCols{3D}{Gen.}}}
& \multicolumn{3}{>{\centering\arraybackslash}m{33.1pt}|}{\ctGrid{33.1pt}{\textbf{Control}}{}{\ctControlCols{\ctCamera}{\ctTime}{\ctObject}}}
& \multicolumn{3}{>{\centering\arraybackslash}m{65.6pt}@{}}{\ctGrid{65.6pt}{\textbf{Interaction}}{\ctInteractionCols{Full}{Real}{Low}}{\ctInteractionCols{context}{time}{VRAM}}} \\
\midrule
\multicolumn{11}{c}{\cellcolor{ctGreen!12!white}Reconstruction} \\
SHARP~\cite{lit_sharp} & \ctYes & \ctNo & \ctYes & \ctNo & \ctYes & \ctNo & \ctNo & \ctNo & \ctYes & \ctYes \\
WorldMirror 2.0~\cite{eval_worldmirror2} & \ctYes & \ctYes & \ctYes & \ctNo & \ctYes & \ctNo & \ctNo & \ctYes & \ctYes & \ctNo \\
LagerNVS~\cite{lit_lagernvs} & \ctYes & \ctYes & \ctNo & \ctNo & \ctYes & \ctNo & \ctNo & \ctYes & \ctYes & \ctYes \\
\midrule
\multicolumn{11}{c}{\cellcolor{ctBlue!12!white}Generative Rendering} \\
NeoVerse~\cite{lit_neoverse} & \ctYes & \ctYes & \ctYes & \ctYes & \ctYes & \ctYes & \ctYes & \ctNo & \ctNo & \ctNo \\
Vista4D~\cite{lit_vista4d} & \ctYes & \ctYes & \ctYes & \ctYes & \ctYes & \ctNo & \ctYes & \ctYes & \ctNo & \ctNo \\
Atlas~\cite{lit_atlas} & \ctNo & \ctYes & \ctYes & \ctYes & \ctYes & \ctNo & \ctYes & \ctNA & \ctNo & \ctNA \\
\midrule
\multicolumn{11}{c}{\cellcolor{ctGray!12!white}Interactive Worlds} \\
InSpatio~\cite{lit_inspatio,table1_inspatio15} & \ctYes & \ctYes & \ctYes & \ctYes & \ctYes & \ctYes & \ctNo & \ctNo & \ctYes & \ctNo \\
Matrix-Game 4.0~\cite{lit_matrix4} & \ctYes & \ctNo & \ctNo & \ctYes & \ctYes & \ctNo & \ctYes & \ctNo & \ctYes & \ctYes \\
EdenLive~\cite{lit_edenlive} & \ctYes & \ctYes & \ctNo & \ctYes & \ctYes & \ctNo & \ctYes & \ctNo & \ctYes & \ctYes \\
MotionStream~\cite{table1_motionstream} & \ctNo & \ctNo & \ctNo & \ctYes & \ctYes & \ctNo & \ctYes & \ctNo & \ctYes & \ctYes \\
Frameboy~\cite{lit_frameboy} & \ctNo & \ctYes & \ctYes & \ctYes & \ctYes & \ctNo & \ctNo & \ctNA & \ctYes & \ctNA \\
Genie 4~\cite{table1_genie4} & \ctNo & \ctNo & \ctNo & \ctYes & \ctYes & \ctNo & \ctYes & \ctNA & \ctYes & \ctNA \\
\midrule
\multicolumn{11}{c}{\cellcolor{ctGap}\textbf{Research Gap: Making Captured Videos Playable in Real Time}} \\
\multicolumn{11}{c}{\cellcolor{ctGap}\includegraphics[height=1.3em]{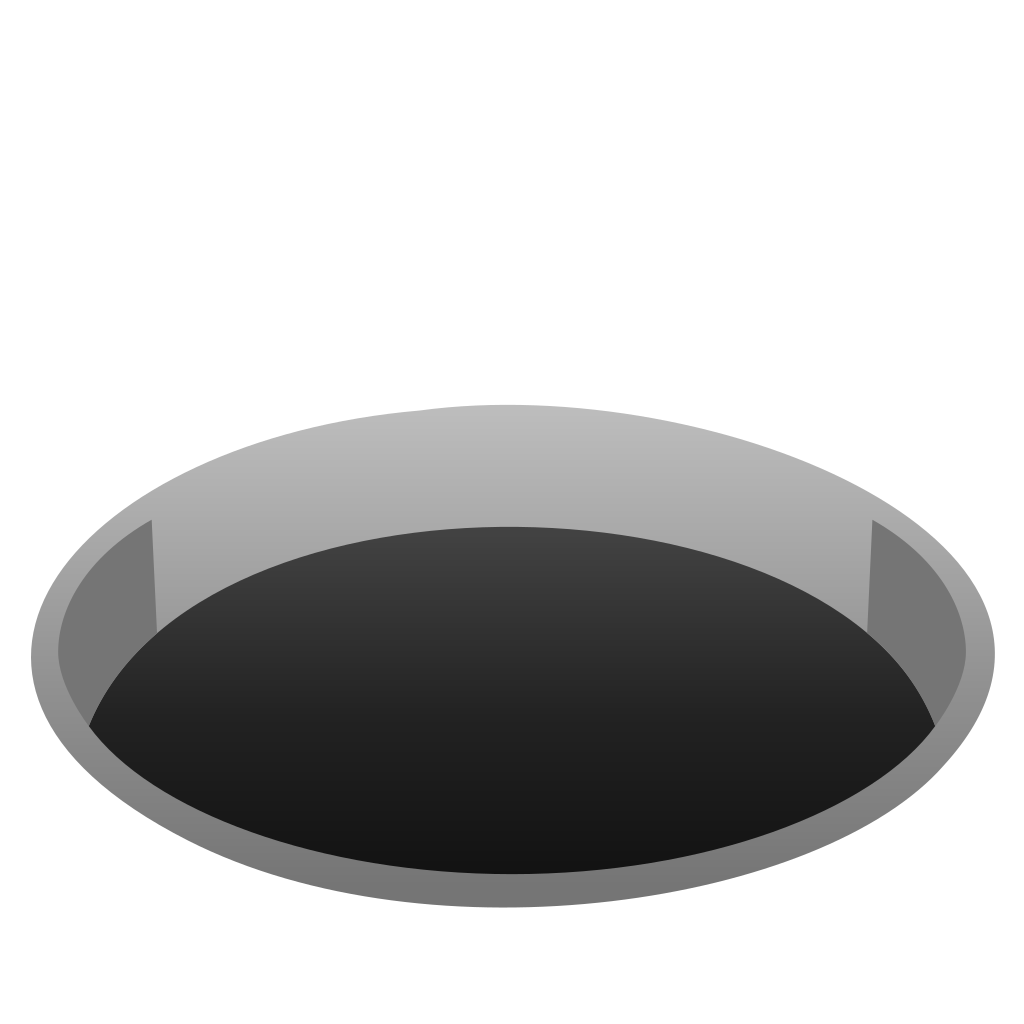}} \\
\noalign{\vskip\dimexpr\aboverulesep+\lightrulewidth+\belowrulesep\relax}
\textbf{NanoRelive} & \ctYes & \ctYes & \ctYes & \ctYes & \ctYes & \ctYes & \ctYes & \ctYes & \ctYes & \ctYes \\
\bottomrule
\end{tabular}
\endgroup
\end{table}

Meeting these requirements calls for both a controllable scene representation and faithful visual synthesis. Feed-forward reconstruction provides explicit geometry for rendering and scene manipulation~\cite{lit_sharp,lit_da3}. Reusing scene features avoids processing the input again for each view~\cite{lit_lagernvs}, but geometric renderings can contain gaps and artifacts. Video generators can complete missing appearance~\cite{lit_vista4d,lit_neoverse}, provided their synthesis cost fits the interaction budget.

Faithful feedback further requires information distributed across the recording: distant frames can reveal complementary parts of the same scene. Attending to all dense source observations provides global context at substantial per-view cost, while local references expose only part of this evidence. A practical replay system must therefore combine camera, recorded-time, and object control with global source context and low-cost generative feedback. Table~\ref{tab:replay-capabilities} summarizes how existing approaches support this combination.

\begin{figure*}[t]
  \centering
  \includegraphics[width=\linewidth,trim=24.5bp 36.5bp 5.5bp 22bp]{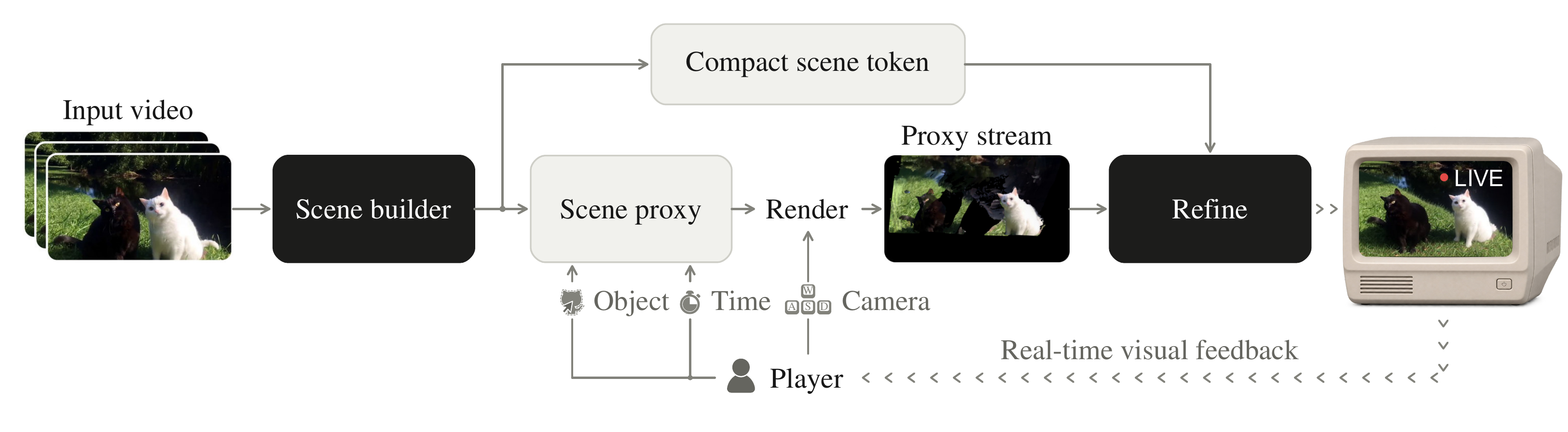}
  \caption{\textbf{NanoRelive framework.} A shared scene builder converts the input video into an editable proxy and compact scene tokens. Users control the camera, time, and objects through the proxy. The refiner uses the resulting proxy renderings and reusable scene tokens for lightweight refinement, providing high-fidelity feedback in real time. Here, the player moves the white cat to the right.}
  \label{fig:overview}
\end{figure*}

We introduce \textbf{NanoRelive}, a framework for real-time video replay that separates world state from visual synthesis (Fig.~\ref{fig:overview}). \textbf{Our key insight is to store the world in an editable scene proxy and compact scene tokens, so that high-fidelity replay becomes lightweight visual refinement after each interaction.} We use a scene of 3D Gaussians as the proxy, giving camera, recorded-time, and object control a common interface. Users can freeze the action for bullet-time viewing or resume playback from a new viewpoint. By manipulating selected Gaussian groups, they can move, rotate, resize, duplicate, split, or remove objects, combining these edits with camera and time control (Fig.~\ref{fig:object-edit-selected8}). The refiner converts the resulting proxy renderings into visual feedback using compact scene tokens as \mbox{global source context}.

To make this interaction loop efficient, a shared scene builder constructs the Gaussian proxy and compact scene tokens from a single image, multiple views, or a video. It predicts depth and cameras, directly constructs the Gaussian proxy from geometry and source colors, and aggregates observations into compact scene tokens. This shared construction avoids a separate scene encoder and per-scene optimization. Joint image and geometry supervision adapts the representation for synthesis while preserving geometric capabilities. Reusing the proxy and scene tokens avoids repeated source encoding, while one-step refinement reduces the work required after each interaction. Depth, cameras, and the Gaussian scene remain available \mbox{alongside synthesized views}.

Experiments across diverse scenes place NanoRelive on the quality--compute Pareto frontier for reconstruction, Gaussian rendering, and novel-view synthesis. Across static and dynamic tasks, it synthesizes novel views at 43 FPS with a perceptual distance (DISTS) of 0.139 and peak GPU memory of 15.6 GiB---20.9$\times$ the rendering throughput, 24\% lower perceptual distance, and 43\% less peak memory than InSpatio 1.5 (Table~\ref{tab:view-synthesis} and Fig.~\ref{fig:static-efficiency}).

Our contributions are:

\begin{itemize}[leftmargin=*,itemsep=3pt,topsep=4pt]
  \item \textbf{Interactive Video Replay.} We introduce NanoRelive, a framework that turns real-world videos into playable worlds with camera, recorded-time, and object control, combining generative fidelity with real-time, memory-efficient synthesis.
  \item \textbf{Shared Scene Builder.} A shared builder constructs an editable Gaussian proxy and compact scene tokens, which are reused by a one-step refiner to reduce the computation required after each interaction.
  \item \textbf{Joint Reconstruction and Synthesis.} Joint image and geometry supervision adapts the shared representation for visual synthesis while preserving its \mbox{geometric capabilities}.
\end{itemize}

We will fully open-source our code, model weights, interactive system, and training and evaluation pipelines.

\section{Related Work}
\label{sec:related-work}
\paragraph{Reconstruction.}
Reconstruction turns observations into a reusable scene that supports new viewpoints and explicit spatial edits.
The field has progressed from per-scene fitting~\cite{lit_nerf,lit_3dgs} to feed-forward geometric prediction~\cite{lit_dust3r,lit_vggt,eval_mapanything}, and then to directly renderable Gaussian representations.
Within this progression, cross-view matching provides geometric structure~\cite{lit_pixelsplat,lit_mvsplat,lit_depthsplat}, while geometric pretraining broadens reconstruction to uncalibrated images~\cite{lit_anysplat,lit_da3,lit_worldmirror,eval_worldmirror2}.
Single-image prediction~\cite{lit_sharp} and geometry-guided decoding~\cite{lit_infinisplat} further extend the input scope and improve surface coherence.
For videos, time-dependent Gaussians expose the recorded event~\cite{lit_btimer,lit_4dgt,eval_nopo4d}; motion scaffolds support dynamic editing~\cite{table1_mosca}, and generated observations can assist 4D construction~\cite{table1_aeon}.
These advances make scene state accessible, but directly rendering that state can leave gaps and artifacts where observations or geometry are incomplete.
Building on LoopViM~\cite{loopvim}, NanoRelive uses one scene builder to construct both an editable Gaussian proxy and compact source context, so generative refinement can recover appearance beyond the proxy's incomplete raw rendering.

\paragraph{Generative rendering.}
Generative models address this appearance gap by conditioning synthesis on the captured scene and the requested change.
Video reshooting couples source frames with target cameras~\cite{lit_recammaster}, with geometric \mbox{reprojection} supplying spatial guidance~\cite{lit_trajectorycrafter}.
Explicit 4D scenes extend this control from camera motion to scene recomposition, as in Vista4D~\cite{lit_vista4d} and NeoVerse~\cite{lit_neoverse}; independent source-time conditioning further enables event retiming~\cite{table1_bullettime}.
Combining source observations, rendered geometry, and generated history supports exploration and edit propagation~\cite{table1_worldinworld}, while Atlas~\cite{lit_atlas} brings reconstruction and generative editing into a common interface, including frozen-time reframing of captured video~\cite{lit_atlas_video}.
The resulting controls do not alone make visual feedback immediate: Vista4D and NeoVerse synthesize videos offline.
Refinement offers another route, using image or causal video priors to repair scene renderings~\cite{lit_difix3d,lit_artifixer}; Difix3D+~\cite{lit_difix3d} already demonstrates single-step image refinement.
Joint reconstruction--generation training also appears in MVSplat360~\cite{lit_mvsplat360}.
NanoRelive combines joint adaptation with one-step refinement: the editable proxy and compact scene tokens provide complementary spatial and appearance conditions for real-time feedback under camera, time, and object control.

\paragraph{Interactive worlds.}
\looseness=-1 Streaming generation closes the interaction loop, but the available controls depend on how a system represents its world.
Source-video warping with autoregressive synthesis enables real-time camera and recorded-time control in InSpatio~\cite{lit_inspatio} and InSpatio~1.5~\cite{table1_inspatio15}, whose released interfaces do not expose object editing.
Other routes make motion trajectories~\cite{table1_motionstream}, an image-derived Gaussian scaffold~\cite{table1_moverse}, or engine-maintained state~\cite{lit_edenlive,lit_matrix4} the interface to a streaming generator.
These interfaces support different forms of intervention, from live object motion to navigation and text-directed editing~\cite{table1_editworld}.
Interactive exploration also spans reconstructed captures in Frameboy~\cite{lit_frameboy} and generated world simulations in Genie~4~\cite{table1_genie4}.
The distinction is therefore what remains available to interact with: navigation through a generated world, control of an evolving simulation, or access to the recorded event itself.
NanoRelive preserves the captured event in an editable scene, allowing users to choose its time, change the camera, and manipulate objects together, with source-conditioned generative feedback.

\paragraph{Source context and interaction cost.}
Across these routes, fidelity and efficiency depend on what scene evidence is retained and how much work each new output requires.
Reusable scene encodings amortize source processing across views~\cite{lit_srt,lit_lvsm,lit_lagernvs}, whereas jointly processing source and target tokens, as in decoder-only LVSM~\cite{lit_lvsm}, revisits the dense source context for each query.
Full-context access and compactness thus solve different problems: covering the source observations and reducing the cost of reading them.
Persistent 3D caches preserve spatial evidence for reprojection~\cite{lit_gen3c,lit_voyager}; retrieval selects observations by pose, time, or geometric overlap~\cite{lit_worldmem,lit_lyra2}.
Warping observations into visual history~\cite{lit_warpashistory} and compressing past frames~\cite{lit_framepack} instead adapt the generator's temporal interface.
Compact scene features~\cite{lit_honeycomb} and parametric memory~\cite{lit_worldt3} further show that persistent memory and efficient generation can coexist.
For replay, the source observations are available before interaction.
Our shared builder encodes their global context alongside the editable proxy, without a separate scene encoder.
Reusing both gives each action a spatially grounded starting point and compact appearance context, turning synthesis into lightweight refinement with less \mbox{computation per interaction}.

\section{Method}
\label{sec:method}
\begin{figure}[t]
  \centering
  \includegraphics[width=\linewidth,trim=0.25bp 2.25bp 2.5bp 6.5bp]{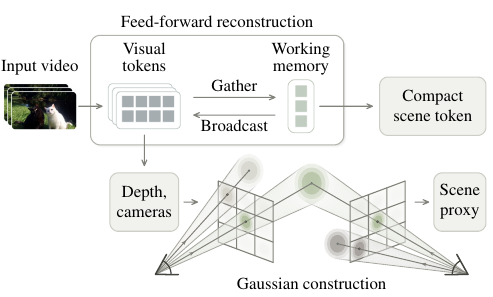}
  \caption{\textbf{Scene builder} produces an editable scene proxy and compact scene tokens. Feed-forward reconstruction gathers information from visual tokens into shared working memory and broadcasts it back to update the tokens. The final memory tokens serve as compact scene tokens, while predicted geometry and source colors directly define the Gaussian proxy.}
  \label{fig:scene-builder}

\end{figure}

\subsection{Overview}
\label{sec:method-overview}

Given source observations $\mathcal I=\{I_i\}_{i=1}^{N}$, we seek to replay the captured world under camera, time, and object control, while retaining the recorded scene dynamics. Our design separates world state from visual synthesis. We represent world state with an editable scene proxy and compact scene tokens. An explicit scene proxy carries the spatiotemporal state, supports object manipulation, and can be rendered from a requested camera. Compact scene tokens supply global context for visual synthesis. A shared scene builder constructs both from the source observations, allowing them to be reused across interactions.

Let $t$ denote the selected time in the recorded video, $\mathcal S_t$ the corresponding scene proxy, $C$ the requested camera pose and intrinsics, and $U$ an object edit. Rendering produces a rendered proxy $\widetilde I$ and an accumulated opacity map $A$:
\begin{equation}
 (\widetilde I,A)=\mathcal R\bigl(U(\mathcal S_t),C\bigr),
 \label{eq:proxy-render}
\end{equation}
where $\mathcal R$ denotes the renderer. Time selects the captured moment; the camera controls how it is viewed. These controls can change independently, and object edits act on the selected proxy.
 During playback, the selected time advances through the recording; when paused, it stays fixed while new views can still be generated.
The refiner combines the rendered proxy with compact scene tokens, local references, and generated history to produce the output. This division lets interaction operate on explicit geometry while synthesis uses the captured scene as context.

\begin{figure*}[t]
  \centering
  \includegraphics[width=\linewidth,trim=19.5bp 19bp 40.25bp 24bp]{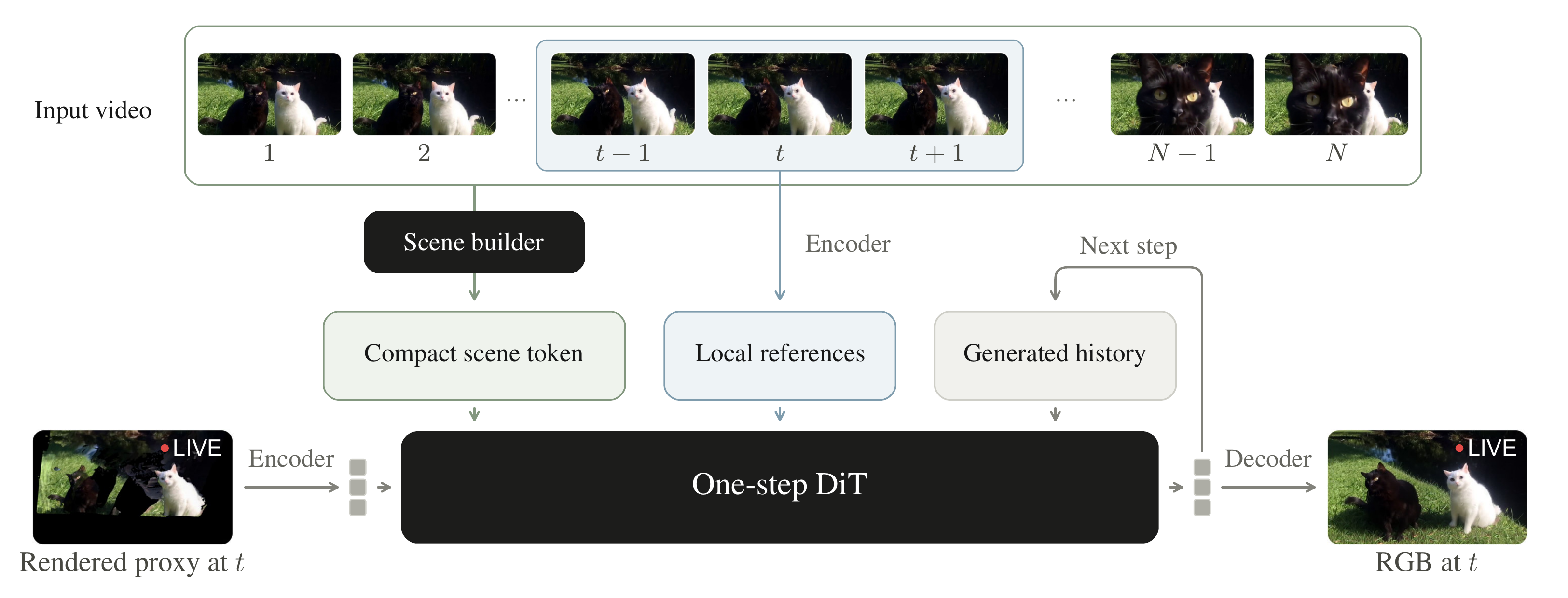}
  \caption{\textbf{Refiner} produces high-fidelity views in one step, using the rendered proxy as an informative starting point. Compact scene tokens retain scene context in fewer tokens, while local references supply observed detail and generated history guides subsequent outputs.}
  \label{fig:refine}
\end{figure*}

\subsection{Shared Scene Builder}
\label{sec:scene-builder}

Multi-view reconstruction integrates observations into a common spatial representation. Our scene builder uses this process to obtain both the scene proxy and compact scene tokens for generation (Fig.~\ref{fig:scene-builder}). The builder maintains view-specific visual tokens and a shared working memory. Visual tokens retain local detail, while memory provides the common interface for cross-view information exchange.

\paragraph{Reconstruction and scene tokenization.}
We gather information from visual tokens across views into shared working memory and broadcast it back to update the tokens. Repeated exchange supports reconstruction in a common coordinate frame.
The reconstruction produces final visual features $X$ and scene tokens $\mathcal M$:
\begin{equation}
 (X,\mathcal M)=\mathcal E_\phi(\mathcal I).
 \label{eq:scene-encoding}
\end{equation} The final working-memory tokens $\mathcal M\in\mathbb R^{L\times d}$ serve as compact scene tokens reused by the refiner across interactions, without a second scene encoder. Geometry pretraining optimizes the working memory for reconstruction; joint learning adds image supervision so that the memory also supports appearance synthesis (Sec.~\ref{sec:joint-learning}). These compact scene tokens provide global context beyond the source frames selected as local references, helping the refiner preserve observed appearance and correct artifacts.
Details of the feed-forward reconstruction are given in Appendix~\ref{sec:supp-builder}.

\paragraph{Geometry to editable Gaussians.}
We instantiate the scene proxy with 3D Gaussians~\cite{lit_3dgs}, which support direct spatial edits and efficient rasterization. From the final visual features $X$, we obtain depth maps $D_i$, intrinsics $K_i$, and camera-to-world poses $(R_i,\mathbf t_i)$:
\begin{equation}
 \bigl\{(D_i,K_i,R_i,\mathbf t_i)\bigr\}_{i=1}^{N}
 =\operatorname{Decode}_{\phi}(X).
 \label{eq:geometry-decode}
\end{equation}
Each Gaussian is constructed from predicted depth, camera parameters, and source colors. Its scales are set by the spatial extent of a sampled pixel cell at its predicted depth~\cite{lit_sharp,method_elasticfusion,method_surface_splatting}. Under the pinhole camera model, a source pixel $\mathbf p=(u,v,1)^\top$ with depth $z=D_i(u,v)$ yields
\begin{equation}
 \begin{split}
 \boldsymbol\mu_{i,\mathbf p}&=R_i(zK_i^{-1}\mathbf p)+\mathbf t_i,\\
 s_x&=\frac{\kappa\delta z}{f_{x,i}},\qquad
 s_y=\frac{\kappa\delta z}{f_{y,i}}.
 \end{split}
 \label{eq:gaussian-construction}
\end{equation}
Here $\delta$ is the sampling stride, $\kappa$ is a scale multiplier, and $f_{x,i},f_{y,i}$ are focal lengths in pixels. At locally constant depth, a $\delta\times\delta$ pixel cell spans $\delta z/f_{x,i}$ by $\delta z/f_{y,i}$ along the camera-plane directions. Per-view Gaussians are aligned in world coordinates using the predicted camera poses. This direct construction supports lightweight scene preparation without an additional learned Gaussian decoder or \mbox{per-scene optimization}.

User-prompted masks~\cite{method_sam2,method_sam3} on the source images select corresponding Gaussians for object control and separate static from dynamic content. Selected groups can be translated, rotated, scaled, duplicated, or removed, with the same refiner synthesizing their edited appearance. For temporal replay, static Gaussians $\mathcal G^{\mathrm{static}}$ from across source frames and dynamic Gaussians $\mathcal G_t^{\mathrm{dynamic}}$ at time $t$ form the scene proxy $\mathcal S_t=\mathcal G^{\mathrm{static}}\cup\mathcal G_t^{\mathrm{dynamic}}$. This fusion is used only at inference; video training uses the selected frame's full Gaussian set. Further construction and replay details \mbox{appear in Appendix~\ref{sec:method-supp}}.

\subsection{\texorpdfstring{\textls[-40]{\fontsize{11}{13.2}\fontseries{b}\selectfont One-Step Refinement with Compact Scene Tokens}}{One-Step Refinement with Compact Scene Tokens}}
\label{sec:refine}
The scene proxy expresses the requested scene state, but incomplete observations and reconstruction errors leave gaps in its rendering. We refine the rendered proxy using complementary global and local context (Fig.~\ref{fig:refine}). The refiner uses these conditions to synthesize the output in one step.

\paragraph{Complementary context.}
The rendered proxy provides target-view layout and observed appearance. Local references provide observed image detail for the current generation block, and generated history conditions the output on preceding predictions. The compact scene tokens provide global context aggregated across the source observations. During replay, these tokens remain fixed while the scene proxy follows the selected time and object edits and generated history evolves with generation.

\paragraph{Scene token attention.}
We condition the refiner on compact scene tokens through an independent attention branch. With tokens $Y$ from the current generation block and projected scene tokens $P(\mathcal M)$, the branch computes
\begingroup
\predisplaypenalty=0
\begin{equation}
 \begin{split}
 A_{\mathcal M}&=\operatorname{softmax}\!\left(
 \frac{Q_R(Y)K_R(P(\mathcal M))^\top}{\sqrt{d_h}}\right),\\
 \Delta Y&=W_o\bigl(A_{\mathcal M}V_R(P(\mathcal M))\bigr),
 \end{split}
 \label{eq:memory-attention}
\end{equation}
\endgroup
Here $d_h$ is the per-head width. The refiner projections $Q_R$ and $K_R$ include query/key normalization, and $W_o$ combines the head outputs. Each query reads $L$ scene tokens, whose keys and values can be cached across replay requests. Thus, access to global context does not require repeatedly attending to dense tokens from all source frames.

\paragraph{One-step DiT.}
We adapt a pretrained video diffusion transformer (DiT) to predict a clean latent directly under these conditions. A pretrained video autoencoder maps RGB inputs to latent representations and decodes predicted latents back to RGB. The rendered-proxy block is formed by rendering each frame at its selected time and camera pose. Let $k$ index generated blocks, $Z_k^g$ be the encoded rendered-proxy block, $O_k$ the mask derived from the opacity map, $L_k$ the local reference latents, and $H_{k-1}$ the preceding generated latent block. With the rendered proxy as a condition, the refiner predicts clean latents from noise in one step:
\begin{equation}
 \begin{split}
 \widehat Z_k&=f_\theta(\epsilon_k,\tau_{\max};
 Z_k^g,O_k,L_k,H_{k-1},\mathcal M),\\
 \epsilon_k&\sim\mathcal N(0,I).
 \end{split}
 \label{eq:one-step}
\end{equation}
Here $\tau_{\max}$ is the initial denoising timestep and $f_\theta$ is the one-step refiner. The predicted latents are decoded to RGB and reused as history for the next block. Compact scene tokens provide global context with fewer tokens, while the rendered proxy offers an informative starting point for one-step refinement. Together, they support lightweight, high-fidelity visual synthesis.

\begin{figure*}[!t]
\begingroup
\renewenvironment{figure*}[1][]{}{}
\input{figures/evaluation-overall-layout}
\par\vspace{14.65pt}
\input{figures/evaluation-efficiency-static}
\endgroup
\end{figure*}

\begin{figure*}[tp]
\centering
\includegraphics[width=\textwidth]{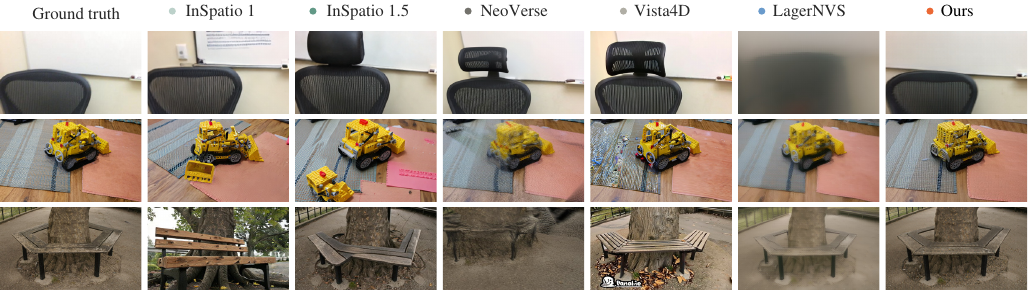}
\caption{\textbf{Novel-view synthesis on benchmarks.} Each row shows the same region in the ground truth and each method's output. NanoRelive preserves the chair backrest, toy vehicle, and bench around the tree.}
\label{fig:qualitative-static}
\end{figure*}

\subsection{\texorpdfstring{\textls[-25]{\fontsize{11}{13.2}\fontseries{b}\selectfont Joint Learning of Geometry and View Synthesis}}{Joint Learning of Geometry and View Synthesis}}
\label{sec:joint-learning}
\looseness=-1 Geometric supervision trains the builder's working memory for reconstruction, whereas visual synthesis also requires appearance information. We jointly optimize the scene builder and refiner with image and geometry losses, so that their shared representation supports both tasks. With scene parameters $\phi$ and trainable refiner parameters $\theta$, the objective is
\begin{equation}
 \mathcal L(\phi,\theta)=\mathcal L_{\rm image}(\widehat I,I)
 +\lambda_{\rm geo}\mathcal L_{\rm geo},
 \label{eq:joint-objective}
\end{equation}
where $I$ is the target image. The image loss combines perceptual, pixel, and coarse spatial supervision; the geometry objective supervises source pointmaps, depth, rays, and cameras.
 Loss details are given in Appendix~\ref{sec:supp-objectives}.

Image gradients reach the scene builder through both compact scene tokens and the rendered RGB proxy. The first path adapts compact scene tokens to generation, while the second adapts the geometry supplying the rendered proxy. The geometry objective retains explicit supervision of the reconstruction throughout this adaptation.

During training, the refiner synthesizes target views from Gaussian renderings at the corresponding cameras and recorded times. This encourages it to follow the rendered scene while using compact scene tokens and local references for appearance. At test time, modifying the Gaussians reuses this learned conditioning interface, enabling zero-shot object editing without edit-specific training.

\makeatletter
\let\originalresultsparagraph\paragraph
\renewcommand{\paragraph}{\@startsection{paragraph}{4}{\z@}%
  {7pt}{-1em}{\normalfont\normalsize\bfseries}}
\makeatother
\paragraph{Implementation details.}
We instantiate the shared scene model with LoopViM~\cite{loopvim} and initialize the refiner from InSpatio-World 1.5~\cite{lit_inspatio,table1_inspatio15}, based on Wan2.1-1.3B. We jointly train the full generator, the independent scene token branch, and the full scene builder, including its image encoder. LoopViM targets geometric reconstruction; here its scene features also condition one-step synthesis and receive image supervision. The pretrained video autoencoder remains frozen. Training mixes single-image, multi-view, and video inputs, supervises all valid output frames, and uses the model's own generated history with gradients detached between blocks. Further details are given in Appendix~\ref{sec:method-supp}.

\section{Experiments}
\label{sec:experiments}
We evaluate reconstruction, raw Gaussian rendering, and novel-view synthesis on the same captured scenes, measuring quality and computation at each stage.

\raggedbottom
\subsection{Evaluation Setup}
\label{sec:evaluation-setup}
\vspace{6pt}
\paragraph{Data and targets.}
We evaluate 99 held-out scenes from 17 datasets, covering 71 static and 28 dynamic scenes. Static tasks synthesize novel views from image sets; dynamic tasks also follow recorded time. Mip-NeRF 360~\cite{eval_mipnerf360} and DyCheck~\cite{eval_dycheck} test generalization beyond the joint-adaptation datasets. We evaluate at $480\times832$ pixels (height $\times$ width).

\vspace{6pt}
Input selection, target handling, and registration are detailed in Appendix~\ref{sec:scoring-details}.

\vspace{8pt}
\paragraph{Metrics and comparisons.}
Tables~\ref{tab:geometry}--\ref{tab:view-synthesis} compare geometric reconstruction, Gaussian rendering, and novel-view synthesis using geometry errors, pose accuracy, PSNR, SSIM, LPIPS~\cite{method_lpips}, and DISTS~\cite{method_dists}.

\vspace{4pt}
Bold and underlined values mark the best and second-best results. Appendix~\ref{sec:experimental-details} specifies the metrics, aggregation, and baseline configurations.

\vspace{7pt}
\paragraph{Computation.}
We report FLOPs for reconstruction, Gaussian rendering, and novel-view synthesis. Appendix~\ref{sec:evaluation-protocol-expanded} provides the stage-specific workloads and counting protocol.

\setlength{\textfloatsep}{12.64pt}
\begin{table}[t]
\centering
\caption{\textbf{Geometric reconstruction.} The shared scene builder retains accurate geometry after joint training for visual synthesis.}
\label{tab:geometry}
\normalfont\rmfamily\microtypesetup{expansion=false}\fontsize{7.2bp}{8.64bp}\selectfont
\setlength{\tabcolsep}{1.5pt}
\renewcommand{\arraystretch}{1.20}
\begingroup\normalfont\rmfamily\microtypesetup{expansion=false}\fontsize{7.2bp}{8.64bp}\selectfont
\begin{tabular*}{\columnwidth}{@{\extracolsep{\fill}}l rrrrrrr@{}}
\toprule
\multirow{2}{*}{Method} & \multicolumn{2}{c}{Points} & \multicolumn{2}{c}{Pose} & \multicolumn{2}{c}{Depth} & \multirow{2}{*}{\shortstack[r]{TFLOPs\\$\downarrow$}} \\
\cmidrule(lr){2-3}\cmidrule(lr){4-5}\cmidrule(lr){6-7}
 & \shortstack[r]{AbsRel\\{(\%) $\downarrow$}} & \shortstack[r]{Inl.\\{(\%) $\uparrow$}} & \shortstack[r]{ATE\\{($10^{-3}$) $\downarrow$}} & \shortstack[r]{AUC$_5$\\{(\%) $\uparrow$}} & \shortstack[r]{AbsRel\\{(\%) $\downarrow$}} & \shortstack[r]{Inl.\\{(\%) $\uparrow$}} & \\
\midrule
LoopViM & \underline{7.9} & 50.1 & \underline{9.2} & \underline{53.2} & \underline{6.8} & 46.4 & \textbf{68.9} \\
DA3-Giant & 12.4 & 51.7 & 25.8 & 53.0 & 10.2 & \underline{48.0} & 378.4 \\
VGGT & 14.4 & 47.8 & 23.4 & 46.3 & 13.1 & 44.3 & 428.3 \\
MapAnything & 13.4 & 39.2 & 36.1 & 32.7 & 10.3 & 38.3 & \underline{283.6} \\
WorldMirror 2.0 & 11.9 & \underline{52.3} & 22.4 & 46.5 & 10.4 & 46.8 & 4266.5 \\
\midrule
\textbf{NanoRelive} & \textbf{7.4} & \textbf{53.8} & \textbf{8.6} & \textbf{54.6} & \textbf{6.4} & \textbf{51.1} & \textbf{68.9} \\
\bottomrule
\end{tabular*}
\endgroup
\end{table}

\begin{table}[t]
\centering
\caption{\textbf{Gaussian rendering.} Novel-view quality of the Gaussian representations before generative refinement.}
\label{tab:gaussian-rendering}
\normalfont\rmfamily\microtypesetup{expansion=false}\fontsize{7.2bp}{8.64bp}\selectfont
\setlength{\tabcolsep}{1.5pt}
\renewcommand{\arraystretch}{1.20}
\begingroup\normalfont\rmfamily\microtypesetup{expansion=false}\fontsize{7.2bp}{8.64bp}\selectfont
\begin{tabular*}{\columnwidth}{@{\extracolsep{\fill}}l rrrrr@{}}
\toprule
Method & \shortstack[r]{PSNR\\(dB) $\uparrow$} & \shortstack[r]{SSIM\\$\uparrow$} & \shortstack[r]{LPIPS\\$\downarrow$} & \shortstack[r]{DISTS\\$\downarrow$} & \shortstack[r]{GFLOPs/\\output $\downarrow$} \\
\midrule
AnySplat & 11.20 & 0.265 & 0.634 & \underline{0.324} & 1994.7 \\
WorldMirror 2.0 & 11.74 & \textbf{0.360} & 0.622 & 0.365 & 5332.1 \\
NeoVerse & \textbf{12.40} & 0.303 & \underline{0.594} & \textbf{0.306} & 3654.9 \\
NoPo4D & 11.08 & 0.273 & 0.634 & 0.324 & \underline{1982.6} \\
\midrule
\textbf{NanoRelive} & \underline{11.96} & \underline{0.341} & \textbf{0.584} & 0.325 & \textbf{618.9} \\
\bottomrule
\end{tabular*}
\endgroup
\end{table}

\begin{figure*}[tp]
\centering
\captionsetup{font={small,rm},skip=10pt}
\microtypesetup{expansion=false}
\setlength{\unitlength}{1bp}
\newcommand{\paneltext}[1]{\raisebox{0pt}[6.6bp][2bp]{\normalfont\rmfamily\small #1}}
\begin{picture}(495,181.86997)
\put(0,0){\includegraphics[width=\textwidth]{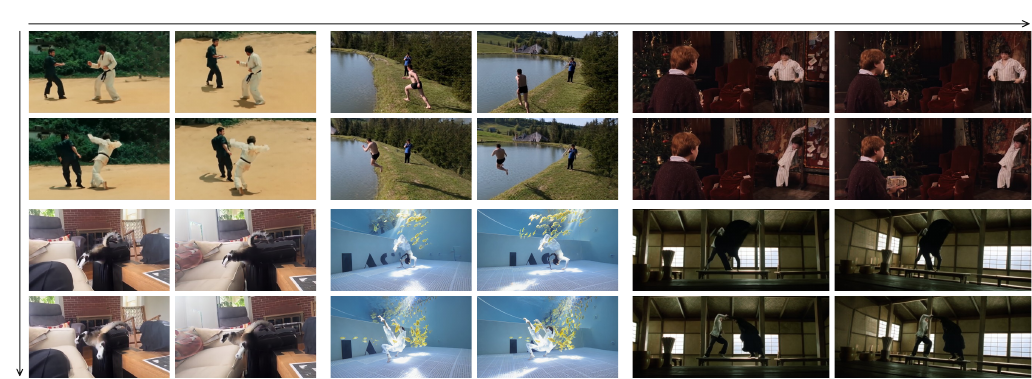}}
\put(254.40000,176.56997){\makebox(0,0){\paneltext{Camera viewpoint}}}
\put(4.70000,84.23499){\makebox(0,0){\rotatebox[origin=c]{90}{\paneltext{Recorded time}}}}
\end{picture}
\caption{Camera and recorded-time control. Each $2\times 2$ block shows NanoRelive outputs from one source video. Within each block, rows hold time fixed, columns hold the viewpoint fixed, and diagonal pairs vary both.}
\label{fig:time-view-control}
\par\vspace{13.2pt}
\begin{picture}(495,90.80714)
\put(0,0){\includegraphics[width=\textwidth]{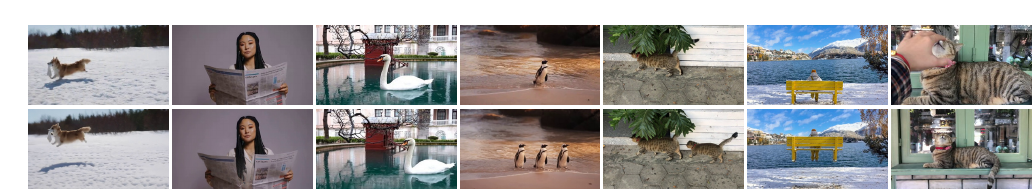}}
\put(47.31429,85.35714){\makebox(0,0){\paneltext{(a) Fly}}}
\put(116.34286,85.35714){\makebox(0,0){\paneltext{(b) Split}}}
\put(185.37143,85.35714){\makebox(0,0){\paneltext{(c) Shift}}}
\put(254.40000,85.35714){\makebox(0,0){\paneltext{(d) Duplicate}}}
\put(323.42857,85.35714){\makebox(0,0){\paneltext{(e) Shrink}}}
\put(392.45714,85.35714){\makebox(0,0){\paneltext{(f) Float}}}
\put(461.48571,85.35714){\makebox(0,0){\paneltext{(g) Remove*}}}
\put(4.70000,59.55536){\makebox(0,0){\rotatebox[origin=c]{90}{\paneltext{Input}}}}
\put(4.70000,19.35179){\makebox(0,0){\rotatebox[origin=c]{90}{\paneltext{Edited}}}}
\end{picture}
\caption{Object editing. Time-aligned inputs (top) and edited results (bottom) show manipulation of the Gaussian scene proxy. Example (g*) demonstrates object removal together with a viewpoint change.}
\label{fig:object-edit-selected8}
\par\vspace{4.5pt}
\end{figure*}
\begin{table}[t]
\centering
\caption{\textbf{Novel-view synthesis.} NanoRelive's refiner converts proxy renderings into high-fidelity views.}
\label{tab:view-synthesis}
\normalfont\rmfamily\microtypesetup{expansion=false}\fontsize{7.2bp}{8.64bp}\selectfont
\setlength{\tabcolsep}{1.5pt}
\renewcommand{\arraystretch}{1.20}
\begingroup\normalfont\rmfamily\microtypesetup{expansion=false}\fontsize{7.2bp}{8.64bp}\selectfont
\begin{tabular*}{\columnwidth}{@{\extracolsep{\fill}}l rrrrr@{}}
\toprule
Method & \shortstack[r]{PSNR\\(dB) $\uparrow$} & \shortstack[r]{SSIM\\$\uparrow$} & \shortstack[r]{LPIPS\\$\downarrow$} & \shortstack[r]{DISTS\\$\downarrow$} & \shortstack[r]{TFLOPs/\\output $\downarrow$} \\
\midrule
InSpatio 1 & 14.26 & 0.396 & 0.559 & 0.212 & 14.361 \\
InSpatio 1.5 & 15.42 & 0.422 & 0.518 & \underline{0.182} & 21.593 \\
NeoVerse & 15.03 & 0.413 & 0.560 & 0.227 & 81.215 \\
LagerNVS & \underline{16.54} & \textbf{0.510} & 0.569 & 0.407 & \textbf{5.950} \\
Vista4D & 15.04 & 0.412 & \underline{0.510} & 0.190 & 6649.086 \\
\midrule
\textbf{NanoRelive} & \textbf{17.85} & \underline{0.489} & \textbf{0.436} & \textbf{0.139} & \underline{6.039} \\
\bottomrule
\end{tabular*}
\endgroup
\par\vspace{6pt}
\end{table}

\subsection{Reconstruction and Visual Synthesis}
Figure~\ref{fig:overall-quality-compute} summarizes the quality--computation trade-offs across the three stages; the corresponding tables report the individual metrics. The computation axes for geometric reconstruction and novel-view synthesis are logarithmic, while Gaussian rendering uses a linear axis. The novel-view synthesis axis omits 110--5000 TFLOPs/output.
\paragraph{Geometric reconstruction.}
Table~\ref{tab:geometry} examines whether adaptation for visual synthesis preserves the scene builder's geometric capabilities. NanoRelive improves all six aggregate metrics over LoopViM with the same geometric computation, and achieves the best values among the compared methods. Pointmap and depth AbsRel decrease from 7.9\% to 7.4\% and from 6.8\% to 6.4\%, respectively.

\paragraph{Gaussian rendering.}
Table~\ref{tab:gaussian-rendering} evaluates the representations before generative refinement. NanoRelive has the lowest LPIPS and counted computation, while NeoVerse leads in PSNR and DISTS and WorldMirror 2.0 in SSIM. Its 618.9 GFLOPs per output are lower than the 1982.6--5332.1 GFLOPs of the compared Gaussian methods.

\vspace{4pt}
\paragraph{Novel-view synthesis.}
Table~\ref{tab:view-synthesis} evaluates the complete systems. NanoRelive achieves the highest PSNR and lowest LPIPS and DISTS, while LagerNVS has higher SSIM and slightly lower counted computation. Compared with InSpatio 1.5, NanoRelive increases PSNR from 15.42 to 17.85 dB and reduces counted computation from 21.593 to 6.039 TFLOPs per output, a~reduction~of~about~72\%.

\vspace{7.75pt}
Figure~\ref{fig:qualitative-static} shows NanoRelive preserving the chair backrest, toy vehicle, and tree-bench structure, where competing outputs exhibit structural distortions or blur. Full target views and more examples appear in Appendix~\ref{sec:qualitative-supp}.

\vspace{3pt}
\paragraph{Interactive replay of real videos.}
Figure~\ref{fig:time-view-control} shows replay on casual videos and film clips. From the martial arts block's top-left image, move right for a higher view of the same moment, down for the kick at a fixed viewpoint, or diagonally for the kick from the higher viewpoint. The same interface moves, splits, duplicates, scales, and removes objects. Figure~\ref{fig:object-edit-selected8}(g*) pairs removal with a viewpoint change.

\let\paragraph\originalresultsparagraph
\subsection{Efficiency}
\label{sec:efficiency}
Figure~\ref{fig:static-efficiency} compares overall generation efficiency on a single H100, averaging static and dynamic tasks equally. \mbox{NanoRelive} achieves 15.43 end-to-end FPS and 43.29 \mbox{Rendering FPS}---20.85$\times$ InSpatio 1.5's rendering throughput---with 0.91 s first-target latency and 15.6 GiB peak \mbox{GPU memory}.

NanoRelive has the highest end-to-end throughput among the compared methods; LagerNVS renders faster after source preparation and uses less peak memory. Together with the highest aggregate image-quality score in Fig.~\ref{fig:overall-quality-compute}, these results show NanoRelive's quality--efficiency trade-off. Appendix~\ref{sec:runtime-details} gives the profiling and aggregation protocol, and Appendix~\ref{sec:static-efficiency-by-input} separates static and dynamic tasks.

Table~\ref{tab:training-ablation-4k} summarizes the ablations.

\section{Discussion and Conclusion}
\label{sec:discussion}
\paragraph{Limitations and future work.}
NanoRelive replays recorded states; motion beyond the recording requires additional control of the scene proxy. Large viewpoint changes reveal weakly observed surfaces, while reconstruction and segmentation errors can leave gaps in the proxy.

Large zero-shot edits can conflict with the original scene tokens or local references, weakening edits or restoring removed content (Fig.~\ref{fig:failure-cases}). Training with paired proxy edits and edited videos could improve control fidelity and temporal consistency.

\vspace{7.4pt}
The separation of scene state from visual synthesis also offers a route to virtual filmmaking and immersive revisiting. Trajectories, kinematic controllers, or physical simulators could drive the proxy, with the refiner synthesizing feedback from the resulting states. Extending to these motions requires supervision that aligns edited geometry and source appearance while retaining low interaction cost.

\vspace{1.95pt}
\paragraph{Conclusion.}
NanoRelive makes captured videos playable through a unified interaction loop: users control camera, recorded time, and objects while receiving faithful generative feedback. By reusing an editable Gaussian proxy and compact scene tokens, it turns each interaction into lightweight refinement. This brings diverse real-world inputs, geometric and visual outputs, and flexible controls together with high-fidelity synthesis, real-time feedback, and \mbox{low GPU memory}.

\FloatBarrier
\clearpage
\captionsetup{skip=10pt}
\setlength{\parskip}{0pt plus 1pt}
\setlength{\textfloatsep}{20pt plus 2pt minus 4pt}
\setlength{\dbltextfloatsep}{20pt plus 2pt minus 4pt}
\setlength{\floatsep}{12pt plus 2pt minus 2pt}
\setlength{\dblfloatsep}{12pt plus 2pt minus 2pt}
\setcounter{topnumber}{99}
\setcounter{dbltopnumber}{99}
\section*{Acknowledgments}
This work was supported by the National Natural Science Foundation of China (No. 62602521), Westlake University's Research Center for Industries of the Future, and the Westlake Education Foundation. Gerard is supported by the Carl Zeiss Foundation, DFG (409792180), and BMBF ({\fontencoding{T1}\selectfont T\"ubingen} AI Center, 01IS18039A) and is a member of the Machine Learning Cluster of Excellence (EXC 2064/1, project 390727645). We thank Anpei~Chen and Huachen~Gao for helpful discussions. We also thank \mbox{MiraclePlus} and the Westlake World Model Center~(WMC) \mbox{for computing resources.}

\bibliographystyle{ieeenat_fullname}
{\small
\interlinepenalty=10000
\renewcommand*{\backref}[1]{\unskip\unskip~\mbox{#1}}
\bibliography{references}
}
\clearpage
\appendix
\onecolumn
\setlength{\parskip}{0pt plus 1pt}
\raggedbottom
\setcounter{page}{1}
\renewcommand{\thepage}{S\arabic{page}}
\begingroup
\begin{center}
  {\Large\textbf{\papertitle}\enspace\textnormal{---}\enspace Appendix}\par
  \vspace{10.5pt}
  \begingroup
  \hypersetup{linkcolor=black}
  \newcommand{\navitem}[2]{\hyperref[#1]{\ref*{#1}.~#2\;\textcolor{linkblue}{\pageref*{#1}}}}
  \small\noindent\makebox[\linewidth]{%
  \navitem{sec:qualitative-supp}{Visual Results}\hfill
  \navitem{sec:additional-experiments}{Additional Experiments}\hfill
  \navitem{sec:method-supp}{Implementation and Training}\hfill
  \navitem{sec:experimental-details}{Evaluation Protocol}}\par\vspace{3.7pt}
  \endgroup
\end{center}
\endgroup

\section{Visual Results}
\label{sec:qualitative-supp}

\noindent\textbf{Full views and enlarged details.}
Compare the chair backrest, the outline of the toy vehicle, and the bench around the tree.

\smallskip
\begingroup
\noindent\begin{minipage}{\textwidth}
\centering\captionsetup{type=figure,hypcap=false,font={small,rm},skip=8pt}
\includegraphics[width=\textwidth]{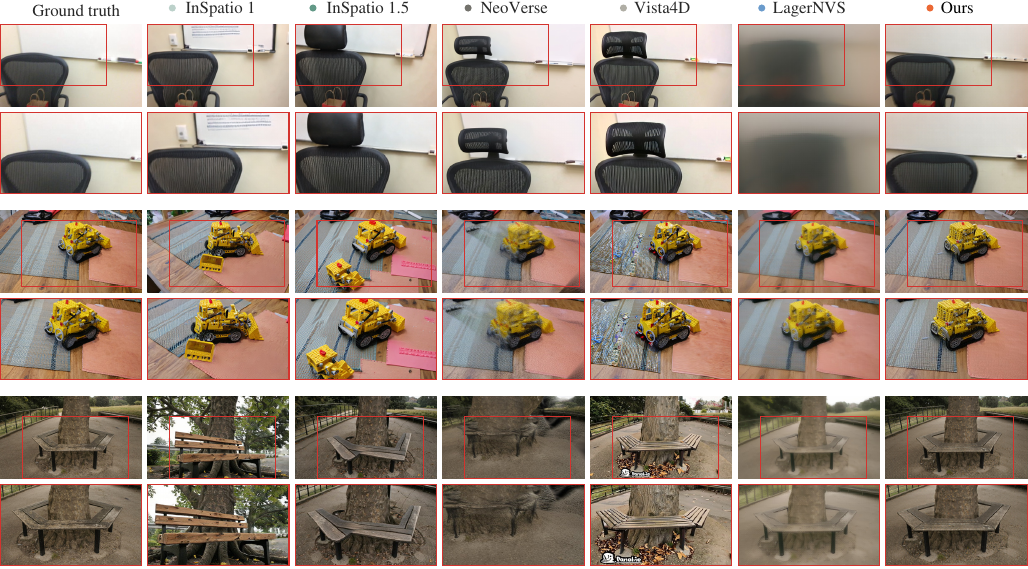}
\caption{\textbf{Full views for the details in Fig.~\ref{fig:qualitative-static}.} The left column shows the ground truth and the others show each method at the same viewpoint. The crops below the red boxes show how closely NanoRelive preserves the shapes in the target view.}
\label{fig:qualitative-static-full}
\end{minipage}\par
\endgroup

\vspace{10pt}
\noindent\textbf{How often does quality improve?}
We compare 71 static scenes at four input counts (284 pairs) and 28 dynamic scenes.

\begingroup
\noindent\begin{minipage}{\textwidth}
\centering\captionsetup{type=figure,hypcap=false,font={small,rm},skip=5pt}
\includegraphics[width=.80\textwidth]{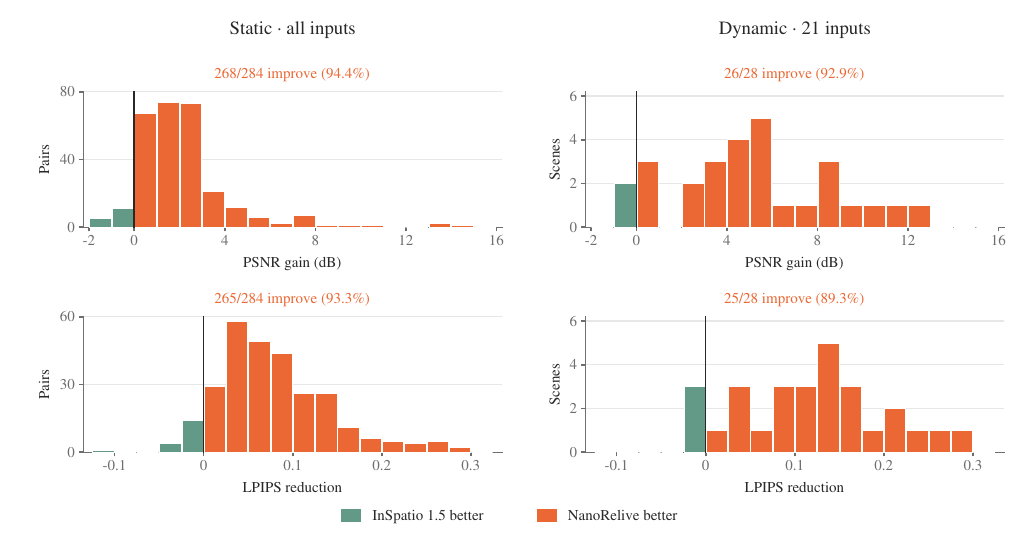}
\caption{\textbf{Paired quality gains over InSpatio~1.5.} Static scenes are on the left and dynamic scenes on the right. Positive values indicate higher PSNR (top) or lower LPIPS (bottom) for NanoRelive. Over 89\% of comparisons favor NanoRelive in each panel.}
\label{fig:quality-gain-distributions}
\end{minipage}\par
\endgroup

\clearpage
\subsection{Additional Novel Views}
Figure~\ref{fig:qualitative-static-supp} shows changes in the room layout, shower fixtures, and stump structure across methods. The comparisons use identical target cameras and crop regions.

\begingroup
\noindent\begin{minipage}{\textwidth}
\centering\captionsetup{type=figure,hypcap=false,font={small,rm},skip=5pt}
\includegraphics[width=\textwidth]{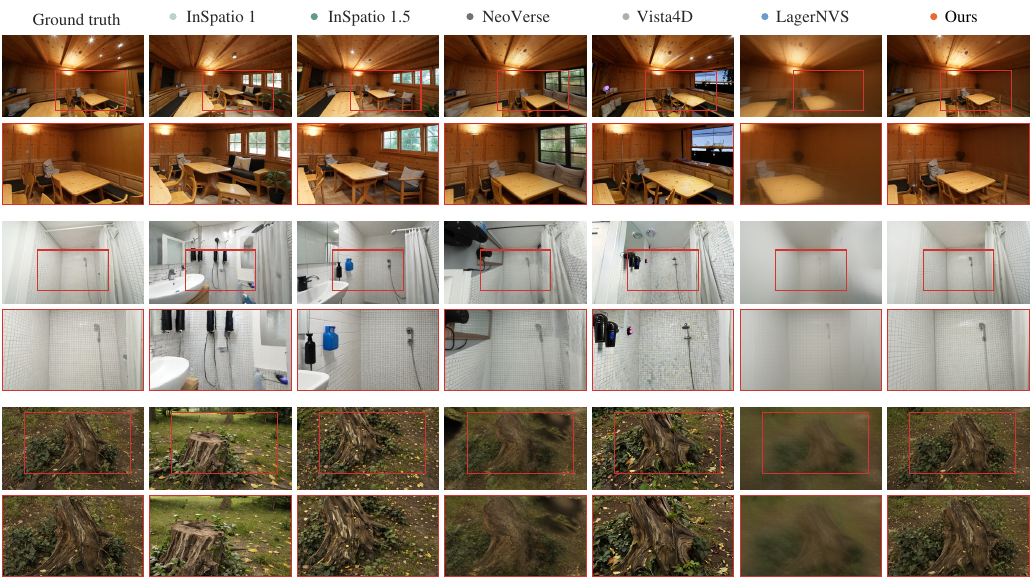}
\caption{\textbf{Additional novel-view comparisons.} Compare each method with the leftmost ground-truth column. The crops below the red boxes show how closely NanoRelive reproduces the table layout, shower fixture, and shape of the stump.}
\label{fig:qualitative-static-supp}
\end{minipage}\par
\endgroup

\medskip
\begingroup
\noindent\begin{minipage}[t]{0.47727\textwidth}\vspace{0pt}
\centering\captionsetup{type=figure,hypcap=false,font={small,rm},skip=5pt}
\includegraphics[width=\linewidth]{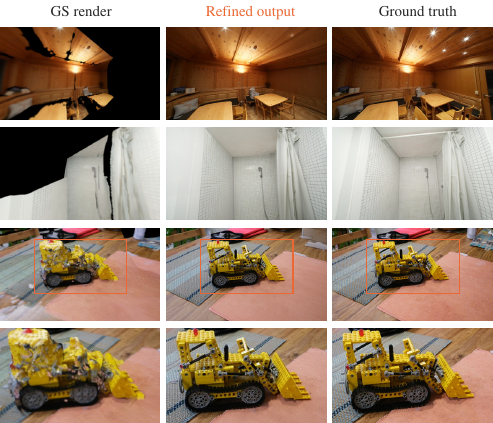}
\caption{\textbf{What refinement recovers.} From left to right are the raw Gaussian rendering, NanoRelive's refined output, and the ground-truth target view. Refinement fills gaps in the two interiors. The bottom row enlarges the same red-boxed area across the three toy images, showing how refinement sharpens the cabin and tracks.}
\label{fig:refinement-examples}
\end{minipage}\hfill
\begin{minipage}[t]{0.47727\textwidth}\vspace{0pt}
\noindent\textbf{From the Gaussian proxy to the target view.}
The interiors in Fig.~\ref{fig:refinement-examples} show how the refiner fills missing surfaces. The toy shows what it can recover where the proxy already covers the object.

\medskip
\noindent\textbf{Room.}
Refinement fills gaps along the ceiling and reconnects the wood paneling.

\medskip
\noindent\textbf{Shower.}
The wall becomes continuous and the fixtures take on more coherent outlines.

\medskip
\noindent\textbf{Construction toy.}
Where the proxy already covers the toy, refinement separates the cabin, tracks, and blade and brings their contours closer to the captured target.
\end{minipage}\par
\endgroup

\clearpage
\subsection{Camera and Recorded-Time Control}
\label{sec:qualitative-controls}
\label{sec:camera-time-gallery}

WorldForge~\cite{lit_worldforge} guides video diffusion by rendering a point cloud along a target camera path. World in World~\cite{table1_worldinworld} conditions autoregressive generation on visual evidence labeled with camera pose and time. For each view in Figs.~\ref{fig:camera-time-gallery-a} and~\ref{fig:camera-time-gallery-b}, NanoRelive selects the Gaussian proxy at the requested time, renders it from the chosen viewpoint, and refines the result in one step.

In Fig.~\ref{fig:camera-time-gallery-a}(a), follow the martial artists down the left column as the action unfolds. Read across a row to see the same instant from three viewpoints.\par
\smallskip
\begingroup
\noindent\begin{minipage}{\textwidth}
\centering\captionsetup{type=figure,hypcap=false,font={small,rm},skip=5pt}
\microtypesetup{expansion=false}
\setlength{\unitlength}{1bp}
\begin{picture}(495,426.0554)
\put(0,0){\includegraphics[width=\textwidth]{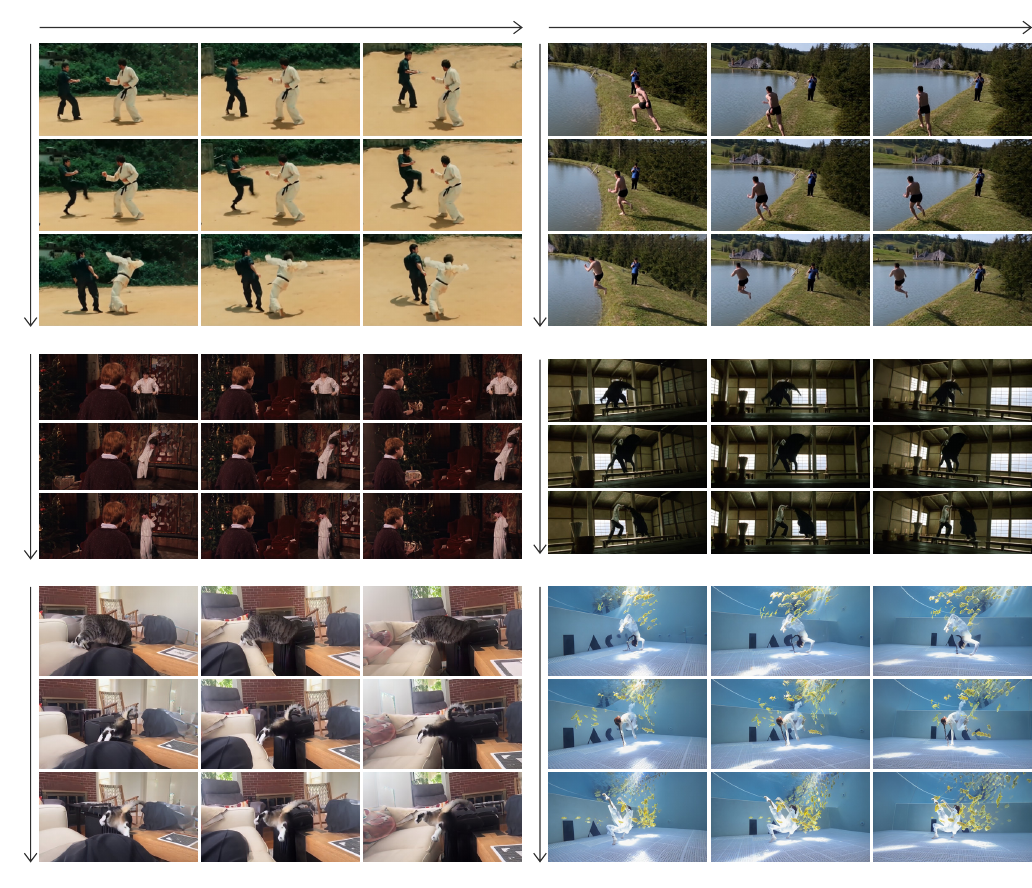}}
\put(134.7500,420.6554){\makebox(0,0){\normalfont\rmfamily\small Camera viewpoint}}
\put(379.2500,420.6554){\makebox(0,0){\normalfont\rmfamily\small Camera viewpoint}}
\put(134.7500,261.8976){\makebox(0,0){\normalfont\rmfamily\small (a) Martial arts}}
\put(379.2500,261.8976){\makebox(0,0){\normalfont\rmfamily\small (b) Diving}}
\put(134.7500,150.1562){\makebox(0,0){\normalfont\rmfamily\small (c) Conversation}}
\put(379.2500,152.8574){\makebox(0,0){\normalfont\rmfamily\small (d) Indoor flip}}
\put(134.7500,4.8000){\makebox(0,0){\normalfont\rmfamily\small (e) Jumping cat}}
\put(379.2500,4.8000){\makebox(0,0){\normalfont\rmfamily\small (f) Underwater dancer}}
\put(4.7,204.0277){\makebox(0,0){\rotatebox[origin=c]{90}{\normalfont\rmfamily\small Recorded time}}}
\end{picture}
\caption{\textbf{Camera and recorded-time control.} Each grid expands a $2\times 2$ example from Fig.~\ref{fig:time-view-control} to three viewpoints and three recorded times. Across a row, the camera moves around the same instant. Down a column, the action advances at a fixed viewpoint. Moving diagonally changes both.}
\label{fig:camera-time-gallery-a}
\end{minipage}\par
\endgroup

\clearpage
\begingroup
\noindent\begin{minipage}{\textwidth}
\centering\captionsetup{type=figure,hypcap=false,font={small,rm},skip=5pt}
\microtypesetup{expansion=false}
\setlength{\unitlength}{1bp}
\begin{picture}(495,501.6513)
\put(0,0){\includegraphics[width=\textwidth]{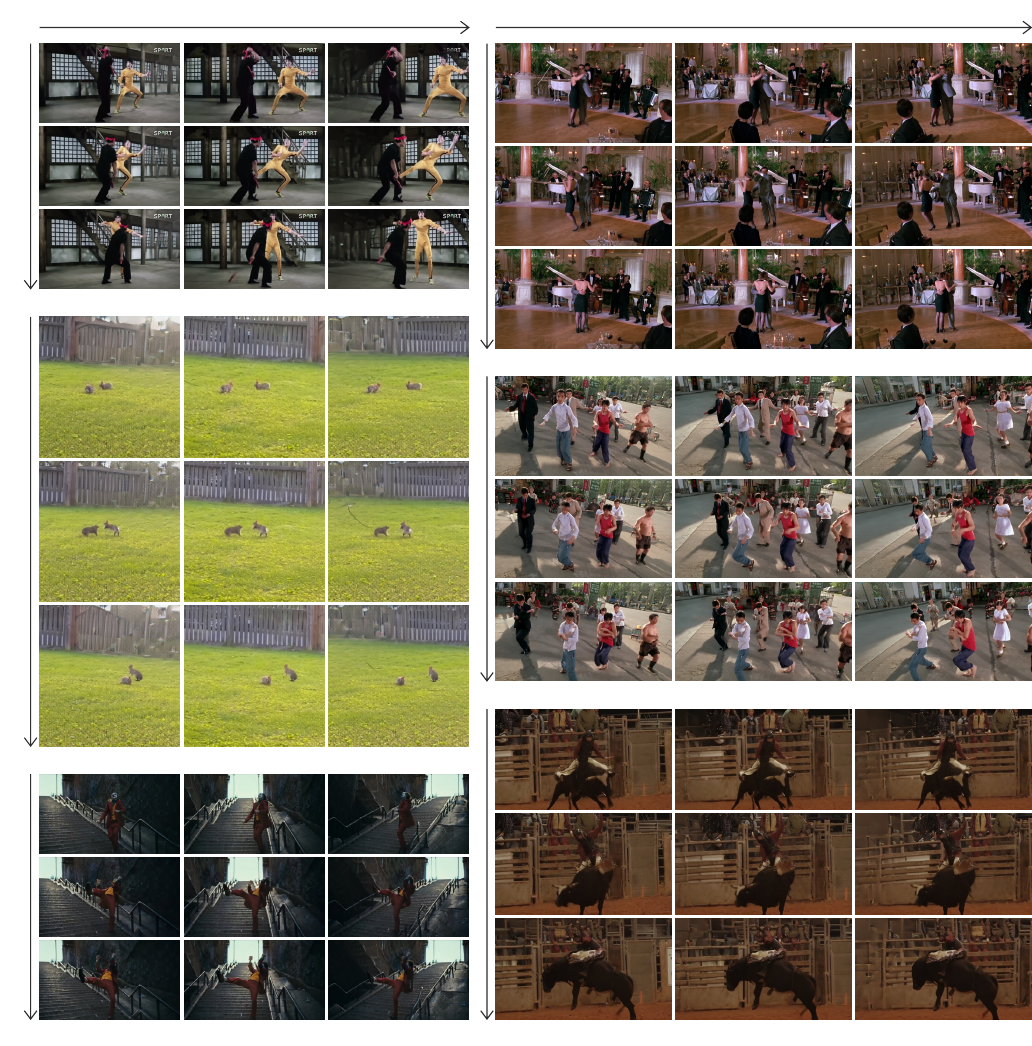}}
\put(122.0238,496.2513){\makebox(0,0){\normalfont\rmfamily\small Camera viewpoint}}
\put(366.5238,496.2513){\makebox(0,0){\normalfont\rmfamily\small Camera viewpoint}}
\put(122.0238,355.3995){\makebox(0,0){\normalfont\rmfamily\small (g) Sparring}}
\put(122.0238,135.8518){\makebox(0,0){\normalfont\rmfamily\small (i) Rabbits}}
\put(122.0238,4.8000){\makebox(0,0){\normalfont\rmfamily\small (k) Staircase dance}}
\put(366.5238,326.7908){\makebox(0,0){\normalfont\rmfamily\small (h) Ballroom dance (wide shot)}}
\put(366.5238,167.1302){\makebox(0,0){\normalfont\rmfamily\small (j) Group dance (close-up)}}
\put(366.5238,4.8000){\makebox(0,0){\normalfont\rmfamily\small (l) Bullfight}}
\put(4.7,241.8257){\makebox(0,0){\rotatebox[origin=c]{90}{\normalfont\rmfamily\small Recorded time}}}
\end{picture}
\caption{\textbf{Camera and recorded-time control in six more scenes.} As in Fig.~\ref{fig:camera-time-gallery-a}, read across to see one instant from different viewpoints and down to follow the motion from one viewpoint. The same controls apply to group choreography and animal motion.}
\label{fig:camera-time-gallery-b}
\end{minipage}\par
\endgroup

\clearpage
\section{Additional Experiments}
\label{sec:additional-experiments}

\subsection{Quality across Input Counts and Scene Types}
\label{sec:quality-input-count}
The static curves use nested sets of 1, 4, 8, and 16 source views. We score geometry on the source views in each set and evaluate raw Gaussian renders and final images at the same target views across all four sets. The dynamic bars summarize 21-frame requests per scene. The plots mark nonzero bar-axis origins.

\paragraph{More observations improve reconstruction.}
From one to 16 inputs, NanoRelive's pointmap and depth AbsRel fall from 14.43\% and 13.33\% to 4.93\% and 4.80\%. The single-view pose curves start at the identity convention (ATE $=0$, AUC $=100\%$). Measured pose AUC rises from 65.62\% at four inputs to 72.74\% at 16.

\noindent\begin{minipage}{\textwidth}
\centering\captionsetup{type=figure,hypcap=false,skip=3pt}
\includegraphics[width=0.95\textwidth]{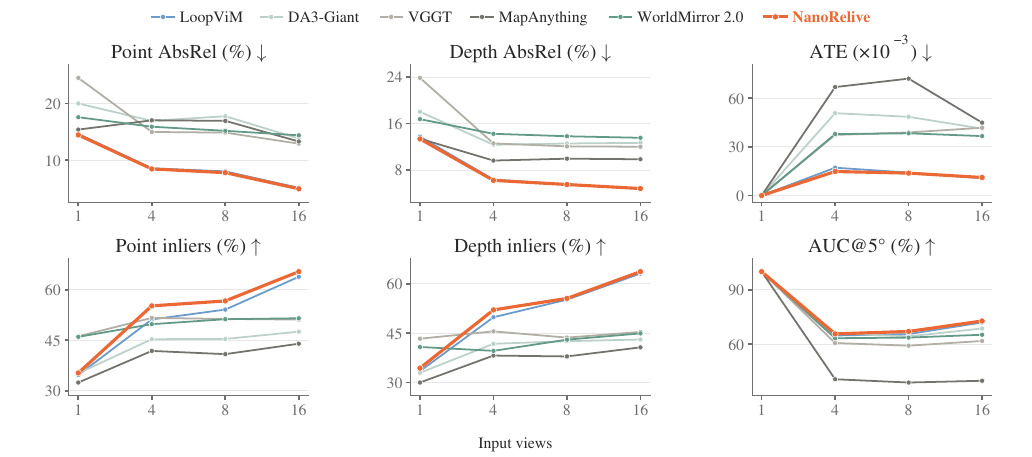}
\caption{\textbf{Static geometric reconstruction.} Each curve tracks one method as source views are added. For NanoRelive, pointmap and depth errors fall (top left and center) while their inlier rates rise (below). The single-view pose uses the identity convention (ATE $=0$, AUC $=100\%$). Measured pose comparisons start at four views.}
\label{fig:quality-input-geometry}
\end{minipage}\par

\paragraph{Reconstruction across changing scene times.}
NanoRelive improves all six dynamic metrics over LoopViM at the same computational cost. DA3-Giant's higher inlier rates alongside higher AbsRel illustrate the difference between measuring a thresholded count and averaging the error.

\noindent\begin{minipage}{\textwidth}
\centering\captionsetup{type=figure,hypcap=false,skip=3pt}
\includegraphics[width=0.95\textwidth]{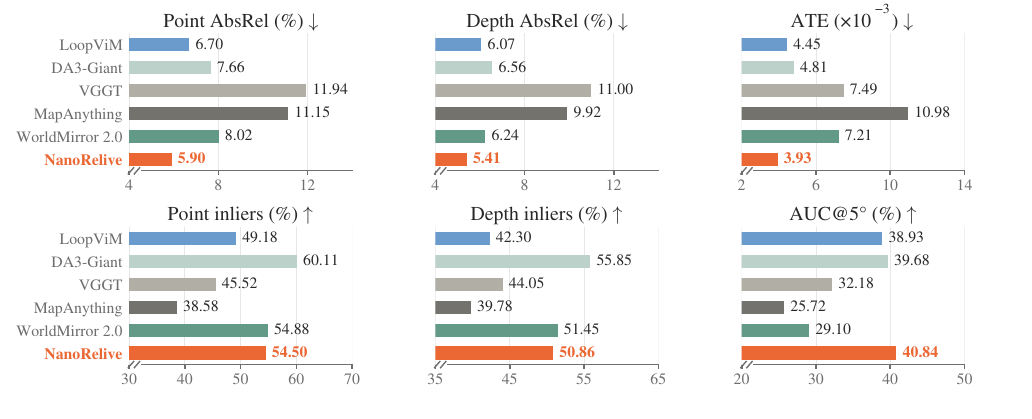}
\caption{\textbf{Dynamic geometric reconstruction.} Each panel compares methods on one metric. NanoRelive has the lowest pointmap, depth, and trajectory errors and the highest pose AUC. DA3-Giant has the highest pointmap and depth inlier rates.}
\label{fig:quality-dynamic-geometry}
\end{minipage}\par

\clearpage
\noindent\textbf{Gaussian rendering.}
The static curves measure how additional observed views improve the raw scene proxy at a fixed target.

\smallskip
\noindent\begin{minipage}{\textwidth}
\centering\captionsetup{type=figure,hypcap=false,skip=3pt}
\includegraphics[width=\textwidth]{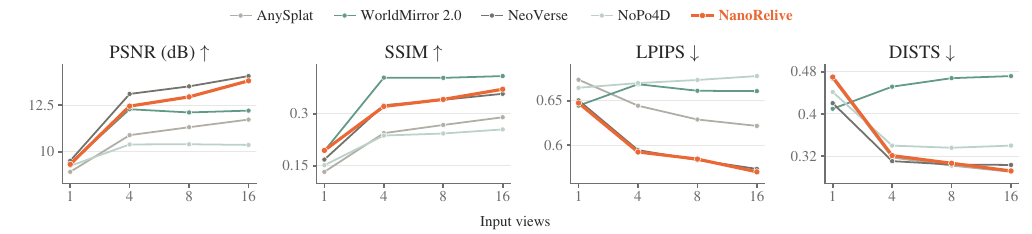}
\caption{\textbf{Static Gaussian rendering.} Curves show raw proxy quality as source views are added. NanoRelive improves on all four metrics, with the largest PSNR and DISTS gains between one and four views.}
\label{fig:quality-input-gs}
\end{minipage}\par

\paragraph{Most of the gain comes from the first few views.}
Adding the first three views accounts for about 70\% of the one-to-16 PSNR gain and 84\% of the DISTS reduction. PSNR improves from one to 16 inputs in all 71 static scenes.

\noindent\begin{minipage}{\textwidth}
\centering\captionsetup{type=figure,hypcap=false,skip=3pt}
\includegraphics[trim=0 11.65bp 0 0,clip,width=\textwidth]{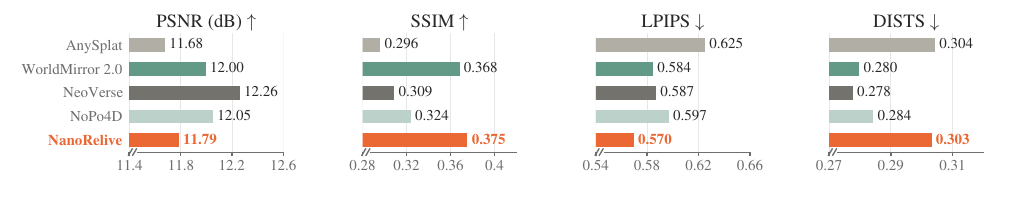}
\caption{\textbf{Dynamic Gaussian rendering.} Bars compare the raw renderings on the same target views across methods. NanoRelive leads in SSIM and LPIPS, while NeoVerse leads in PSNR and DISTS.}
\label{fig:quality-dynamic-gs}
\end{minipage}\par

\paragraph{Final novel views.}
With one view, refinement adds 4.94~dB over the raw proxy. Additional source views still help: PSNR improves from one to 16 inputs in 70 of the 71 static scenes. From one to 16 inputs, PSNR after refinement increases by 2.32~dB on in-domain scenes and 3.08~dB on Mip-NeRF~360.

\smallskip
\noindent\begin{minipage}{\textwidth}
\centering\captionsetup{type=figure,hypcap=false,skip=3pt}
\includegraphics[width=\textwidth]{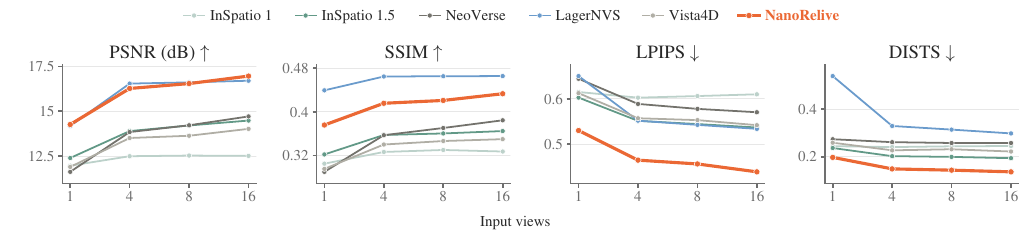}
\caption{\textbf{Static view synthesis.} Each curve follows the final images from one method as more source views become available. NanoRelive has the lowest LPIPS and DISTS at every input count.}
\label{fig:quality-input-final}
\end{minipage}\par

\paragraph{Refinement changes the dynamic comparison.}
On the same 21 time-matched targets per dynamic scene, refinement raises NanoRelive's PSNR by 7.91~dB over its raw Gaussian rendering.

\smallskip
\noindent\begin{minipage}{\textwidth}
\centering\captionsetup{type=figure,hypcap=false,skip=3pt}
\includegraphics[trim=0 11.65bp 0 0,clip,width=\textwidth]{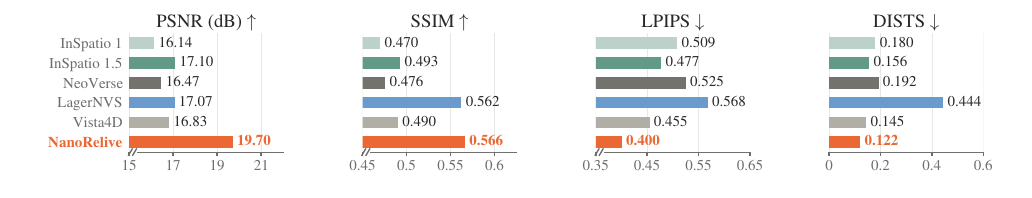}
\caption{\textbf{Dynamic view synthesis.} Bars compare final outputs at the target views used in Fig.~\ref{fig:quality-dynamic-gs}. After refinement, NanoRelive leads on all four metrics.}
\label{fig:quality-dynamic-final}
\end{minipage}\par

\clearpage

\subsection{Refinement from the Same Gaussian Renderings}
\label{sec:shared-gs-refinement}
We compare Difix-ref from Difix3D+~\cite{lit_difix3d}, ArtiFixer 1.3B~\cite{lit_artifixer}, and NanoRelive on the same Gaussian renderings, target cameras, and times. Each refiner uses its native conditioning from the source data. We measure quality and runtime on the same 105 configurations across 33 scenes (Appendix~\ref{sec:runtime-details}). On one H100, we time refinement from input readiness to RGB delivery in CPU memory. We divide by the number of requested targets, take the median over warmed runs per configuration, and apply the benchmark weights.

For an independent target, NanoRelive generates nine frames and uses the ninth. Figure~\ref{fig:static-efficiency} counts all nine frames toward rendering throughput. Figure~\ref{fig:shared-gs-refinement} counts one requested target and includes the time to generate all nine frames.

\medskip
\noindent\textbf{What the fixed proxy reveals.}
Across the 33 scenes, refining the raw Gaussian renderings with NanoRelive raises PSNR from 12.78 to 18.61~dB and lowers DISTS from 0.297 to 0.123. Refinement takes 89.8~ms per target with NanoRelive, 275.0~ms with Difix-ref, and 900.3~ms with ArtiFixer.

\smallskip
\begingroup
\noindent\begin{minipage}{\textwidth}
\centering\captionsetup{type=figure,hypcap=false,skip=3pt}
\includegraphics[width=\textwidth]{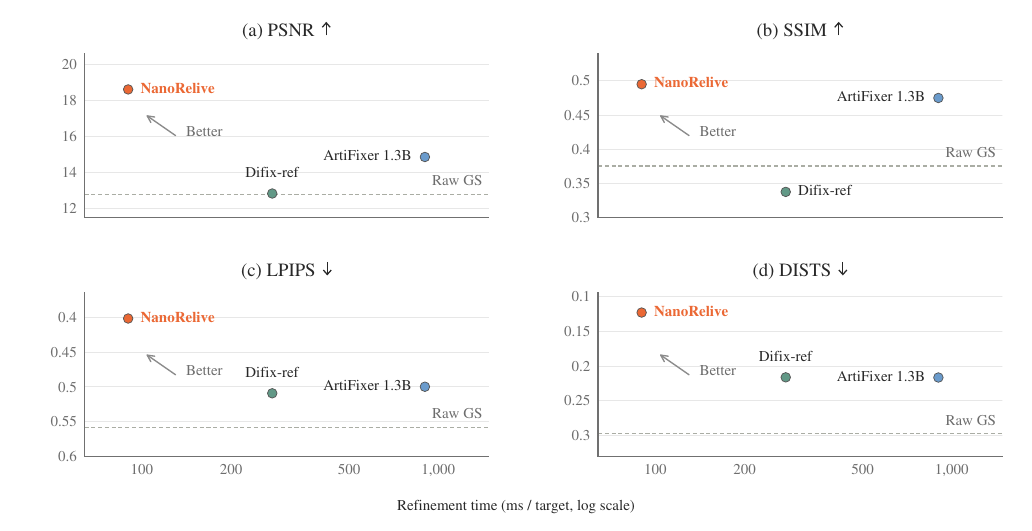}
\caption{\textbf{Refinement on shared Gaussian renderings.} Each point is one refiner. Farther left means less time per target, and higher means better quality on each metric. Dashed lines show the common raw input's quality. NanoRelive is fastest and leads on all four metrics.}
\label{fig:shared-gs-refinement}
\end{minipage}\par
\endgroup

\medskip
\subsection{Training Ablations}
\label{sec:training-ablation}
\begingroup
\noindent\begin{minipage}[t]{.47727\textwidth}\vspace{0pt}
\noindent\begin{minipage}{\columnwidth}
\captionsetup{type=table,hypcap=false,font=small,skip=6pt,justification=raggedright,singlelinecheck=false}
\centering
\caption{\textbf{NanoRelive ablations.} Compare each variant with the full model in the bottom row. The full model leads at all three stages. We report mean scores on the 0--100 scale of Fig.~\ref{fig:overall-quality-compute} over three training seeds at 4,000 updates.}
\label{tab:training-ablation-4k}
\normalfont\rmfamily\microtypesetup{expansion=false}\fontsize{7.2bp}{8.64bp}\selectfont
\setlength{\tabcolsep}{2pt}
\begin{tabular*}{\columnwidth}{@{\extracolsep{\fill}}lrrr@{}}
\toprule
Configuration & \shortstack[r]{Geometric\\reconstruction $\uparrow$}
              & \shortstack[r]{Gaussian\\rendering $\uparrow$}
              & \shortstack[r]{Novel-view\\synthesis $\uparrow$} \\
\midrule
\shortstack[l]{Frozen shared\\scene builder} & 72.50 & 75.15 & 84.35 \\[2pt]
\shortstack[l]{Without compact\\scene tokens} & 73.21 & 75.67 & 81.67 \\[2pt]
\shortstack[l]{Without geometric\\supervision} & 71.21 & 75.04 & 84.16 \\[2pt]
NanoRelive (full) & \textbf{74.12} & \textbf{76.06} & \textbf{85.70} \\
\bottomrule
\end{tabular*}
\end{minipage}\par

\end{minipage}\hfill
\begin{minipage}[t]{.47727\textwidth}\vspace{0pt}
Depth Anything~3~\cite{lit_da3} and WorldMirror~\cite{lit_worldmirror} freeze their reconstruction backbones during Gaussian training. To test the benefit of joint training in NanoRelive, we freeze the shared scene builder, including its image encoder, in the first variant. The other two variants remove scene tokens from the refiner or remove direct geometric supervision while keeping the builder trainable.

\smallskip
Removing scene tokens produces the largest drop in novel-view synthesis (4.03 points). Removing geometric supervision produces the largest drop in reconstruction (2.91 points).
\end{minipage}\par
\endgroup

\clearpage
\subsection{Generation Efficiency}
\label{sec:static-efficiency-by-input}
Figures~\ref{fig:efficiency-generated-static} and~\ref{fig:efficiency-generated-dynamic} separate the two workloads underlying the overall H100 result in Fig.~\ref{fig:static-efficiency}. We average the four static input counts equally. Each of the nine dynamic scenes supplies 21 source and 21 target frames. Appendix~\ref{sec:runtime-details} gives the weights and generated-frame protocol.

\noindent\begin{minipage}{\textwidth}\centering\captionsetup{type=figure}
\includegraphics[width=\textwidth]{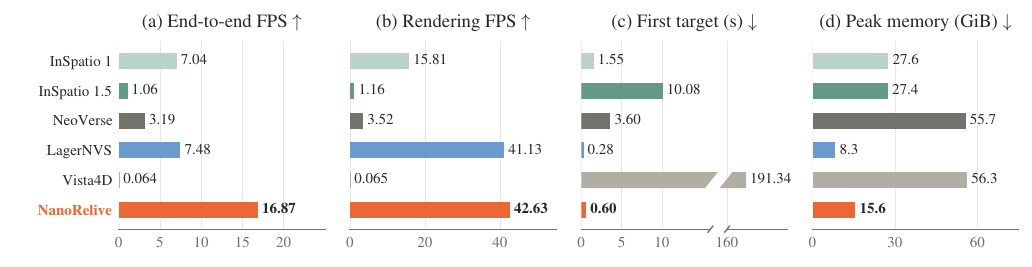}
\caption{\textbf{Static generation efficiency.} End-to-end FPS includes scene preparation, while rendering FPS measures throughput once the scene is ready. The other panels show first-target latency and peak memory. NanoRelive leads in both throughput measures.}
\label{fig:efficiency-generated-static}
\end{minipage}\par\medskip

InSpatio~1.5 performs target-specific projection and fusion on static tasks. Its lower static throughput widens NanoRelive's overall Rendering FPS advantage. On four 93-frame in-domain static sequences, NanoRelive sustains 44.54--45.19 FPS after the opening block.

\vspace{9pt}
\noindent\begin{minipage}{\textwidth}\centering\captionsetup{type=figure}
\includegraphics[width=\textwidth]{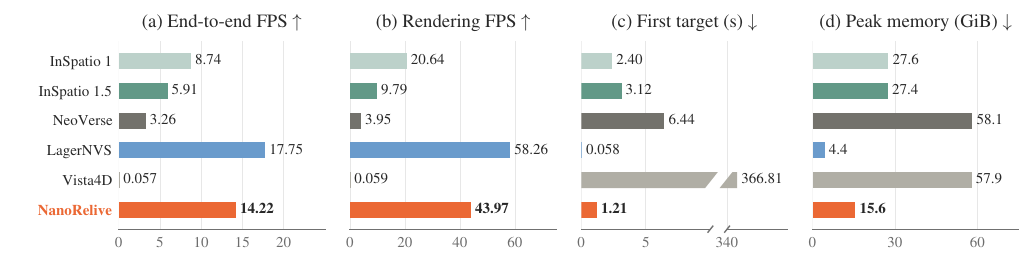}
\caption{\textbf{Dynamic generation efficiency.} The panels compare end-to-end FPS, rendering FPS, first-target latency, and peak memory as in Fig.~\ref{fig:efficiency-generated-static}. On moving scenes, LagerNVS leads in both throughput measures, followed by NanoRelive.}
\label{fig:efficiency-generated-dynamic}
\end{minipage}\par\medskip

On these scenes, NanoRelive achieves $4.49\times$ the Rendering FPS of InSpatio~1.5 with a lower DISTS (0.0992 vs.\ 0.1379). After the opening block, NanoRelive delivers the final 12 frames at 45.20 FPS.

\clearpage
\noindent\textbf{Source preparation and input scaling.}

\noindent\textbf{Task-time decomposition.}
We time four source images and 21 targets from ARKitScenes scene 47670318 on one H100. For each method the two stages come from one run, using the run with median total time when repeats are available. NanoRelive spends 0.23~s preparing the scene and 0.52~s generating the targets (69\% of the 0.75~s total).
\par\smallskip
\noindent\begin{minipage}{\textwidth}\centering\captionsetup{type=figure,aboveskip=3pt}
\includegraphics[width=\textwidth]{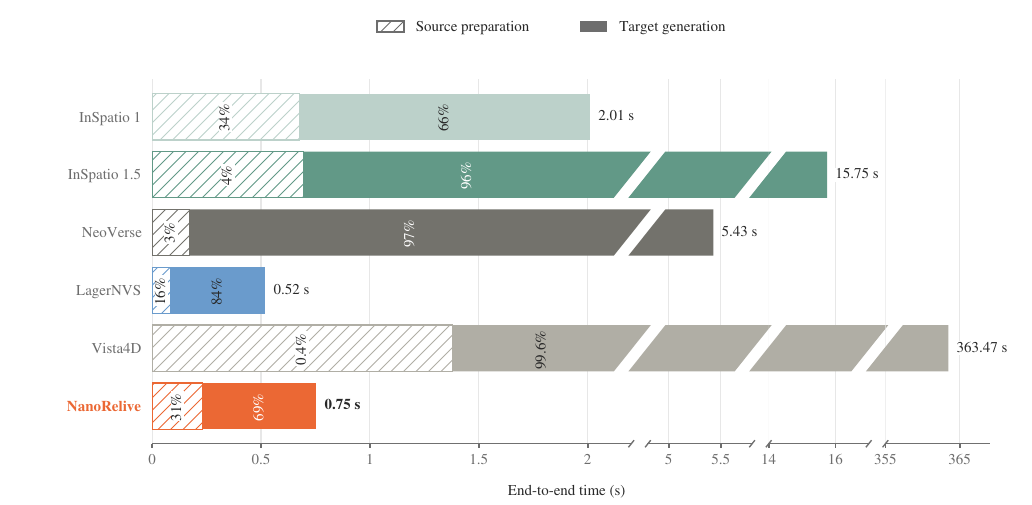}
\caption{\textbf{Time spent preparing the scene and generating targets.} The broken axis shows total time for one representative static task. Hatched and solid segments show scene preparation and target generation, with each share printed inside. Generation accounts for most of the time for every method.}
\label{fig:task-time-breakdown}
\end{minipage}\par

\subsection{Efficiency versus Input Views}
\label{sec:efficiency-input-scaling}
Figure~\ref{fig:efficiency-input-scaling} varies the number of source views over the same 24 static scenes, using the weights in Appendix~\ref{sec:runtime-details}. The throughput and latency panels use logarithmic vertical axes.

\noindent\begin{minipage}{\textwidth}\centering\captionsetup{type=figure,aboveskip=3pt}
\includegraphics[width=\textwidth]{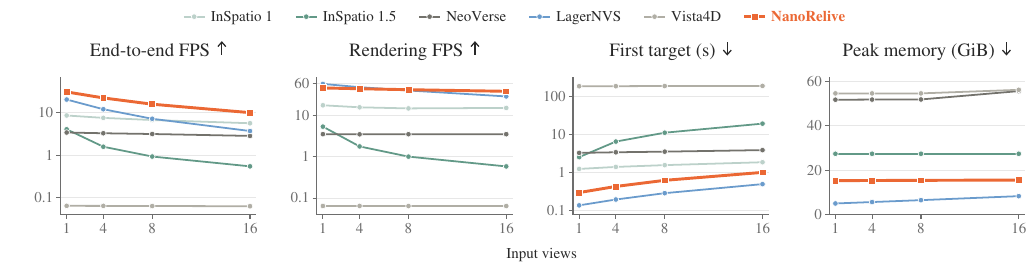}
\caption{\textbf{Efficiency versus source-view count.} Follow each method from one to 16 inputs. NanoRelive takes longer to deliver the first target, but renders above 38 FPS across the range with nearly constant peak memory.}
\label{fig:efficiency-input-scaling}
\end{minipage}\par

\par\vspace{10pt}\noindent\textbf{Throughput and latency.}
From one to 16 inputs, NanoRelive's end-to-end throughput decreases from 31.28 to 10.15 FPS, while Rendering FPS decreases from 46.40 to 38.48. First-target latency increases from 0.30 to 1.03~s. The larger end-to-end decrease reflects the increasing cost of source preparation; reusing the constructed scene keeps subsequent generation fast. NanoRelive has the highest end-to-end throughput at all four input counts.

\par\smallskip\noindent\textbf{Memory.}
NanoRelive's peak allocation grows by 0.26~GiB (1.7\%) from one to 16 inputs. Over the same range, LagerNVS rises from 5.01 to 8.32~GiB.

\clearpage
\subsection{Temporal Consistency and Replay Length}
\label{sec:temporal-and-length}

\noindent\textbf{Temporal consistency across dynamic scenes.}
Each of the six methods processes the same 28 dynamic scenes with separate 21- and 45-frame requests. Source and target lengths increase together, with identical target cameras and ground truth over the first 21 frames. Temporal difference error (TDE) is the mean absolute difference between predicted and ground-truth RGB changes across adjacent frames, with RGB in $[0,1]$. We average scenes within each dataset, then datasets within each domain, and weight ID and OOD equally.

\smallskip
\begingroup
\noindent\begin{minipage}{\textwidth}
\centering\captionsetup{type=figure,hypcap=false,skip=3pt}
\includegraphics[width=\textwidth]{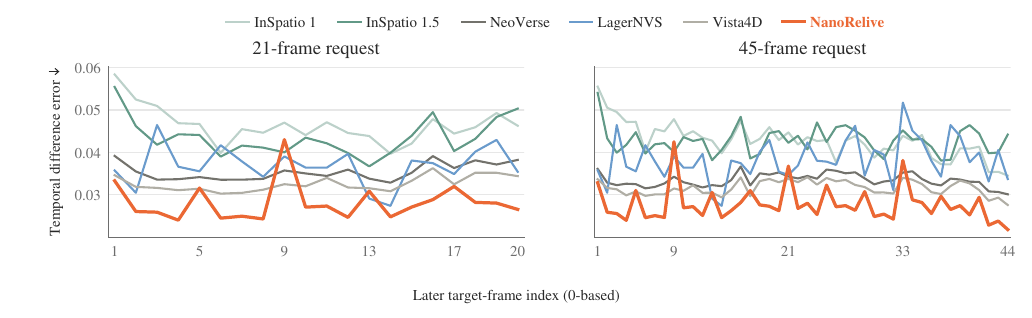}
\caption{\textbf{Temporal consistency during replay.} Separate 21-frame (left) and 45-frame (right) runs use the same target cameras and ground truth for the first 21 frames. Lower curves follow the ground-truth change between consecutive frames more closely. NanoRelive has the lowest mean error at both lengths, with brief increases at block boundaries.}
\label{fig:dynamic-temporal-consistency}
\end{minipage}\par
\endgroup

\smallskip
NanoRelive averages 0.02819 TDE at 21 frames and 0.02776 at 45. In the longer request, error rises at the three block boundaries $8\!\to\!9$, $20\!\to\!21$, and $32\!\to\!33$.

\medskip
\noindent\textbf{Replay efficiency on two DyCheck clips in eager mode.}
On one H100 with preloaded models, we increase source and target lengths together at a fixed target camera. Each point averages both clips through the last length measured on both. The first three panels use logarithmic vertical axes. Latency includes source preparation. Rendering FPS starts after preparation. At 21 and 45 frames we take the median of three warmed runs per clip, except for Vista4D. Vista4D and longer requests use one run per clip.

\smallskip
\begingroup
\noindent\begin{minipage}{\textwidth}
\centering\captionsetup{type=figure,hypcap=false,skip=3pt}
\includegraphics[width=\textwidth]{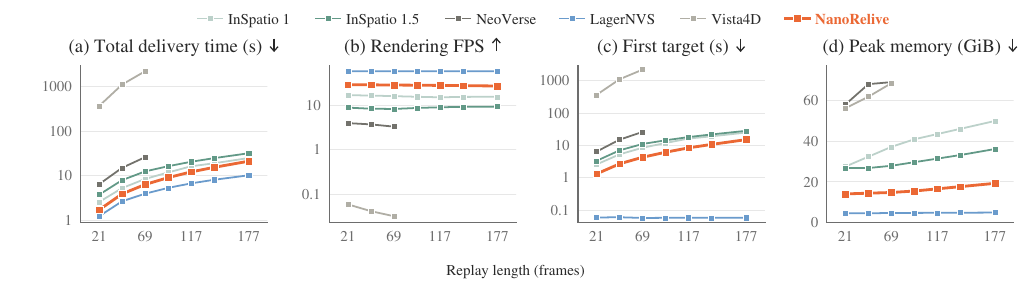}
\caption{\textbf{Efficiency as replay length increases.} Source and target sequences grow together. Each curve ends at the longest sequence measured on both clips for that method. NanoRelive takes longer to deliver both the first target and the full clip, while its rendering throughput changes little.}
\label{fig:dycheck-replay-length}
\end{minipage}\par
\endgroup

\vspace{10pt}
All six methods reach 69 frames and four reach 177 in this comparison. From 21 to 177 frames, NanoRelive's Rendering FPS decreases from 28.78 to 26.81 and peak memory rises from 14.11 to 19.32~GiB. Source preparation takes 1.01 and 14.68~s, respectively, accounting for most of the increase in first-target latency. Synchronized ground-truth RGB covers the first 45 target frames on these clips.

\clearpage
\subsection{Failure Cases}
\label{sec:failure-cases}

Figure~\ref{fig:failure-cases} shows where the refined output departs from the requested edit or viewpoint. Compare the proxy and output to locate the change, then check the source frame for details that return.

\newcommand{\failureColumns}{%
  \makebox[.326\linewidth]{\small Captured frame}\hfill
  \makebox[.326\linewidth]{\small Target GS}\hfill
  \makebox[.326\linewidth]{\small NanoRelive}\par
  \vspace{2pt}}
\newcommand{\failureTriplet}[2]{%
  \noindent\includegraphics[width=.326\linewidth]{figures/failure-cases/#1-0.jpg}\hfill
  \includegraphics[width=.326\linewidth]{figures/failure-cases/#1-1.jpg}\hfill
  \includegraphics[width=.326\linewidth]{figures/failure-cases/#1-2.jpg}\par
  \vspace{1.5pt}{\small #2}\par}

\vspace{5pt}
\begingroup
\noindent\begin{minipage}{\textwidth}
\centering
\captionsetup{type=figure,hypcap=false,font={small,rm},skip=5pt}
\begin{minipage}[t]{.487\linewidth}
  \centering\failureColumns
  \failureTriplet{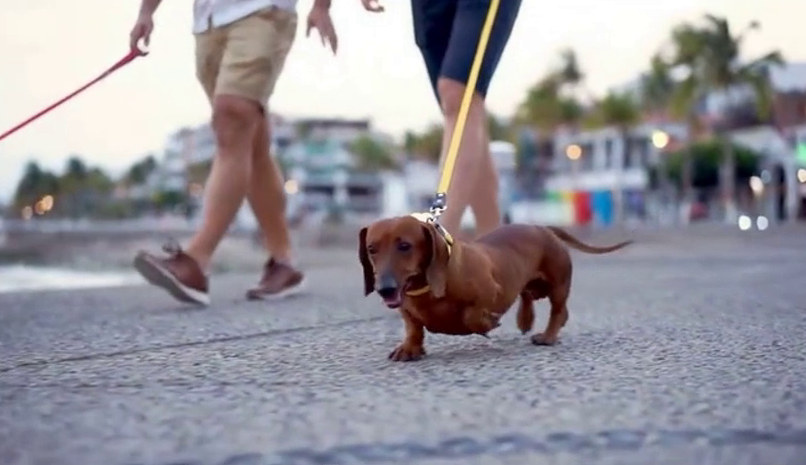}{(a) The stretched dog returns toward its original shape}
  \vspace{6pt}
  \failureTriplet{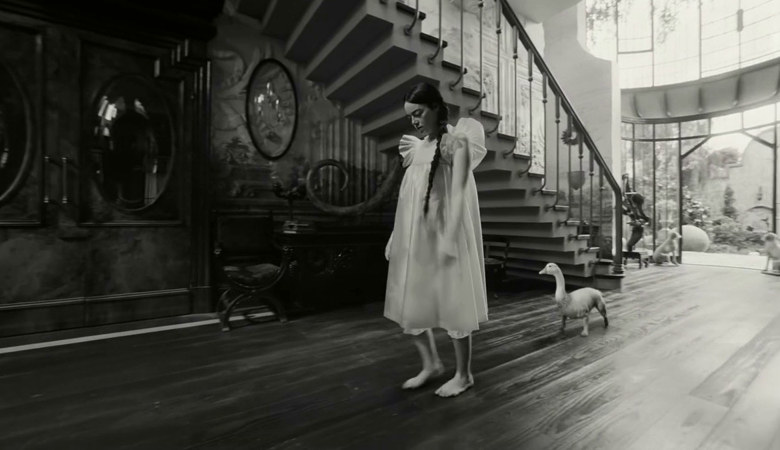}{(c) A second goose appears at the original position}
  \vspace{6pt}
  \failureTriplet{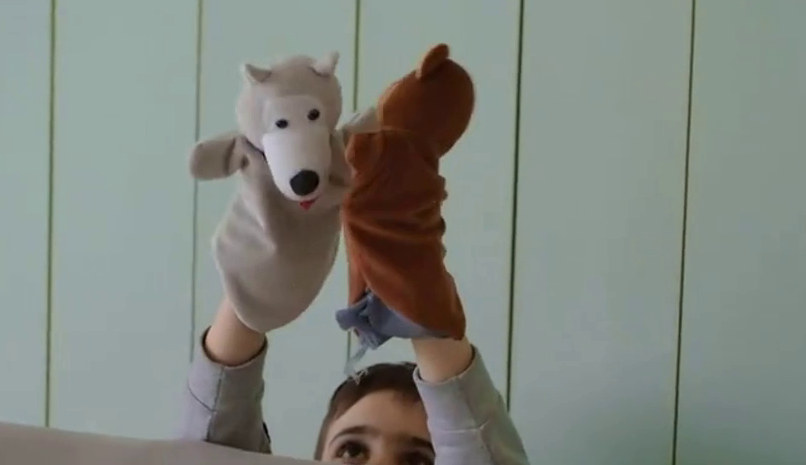}{(e) The puppets regain their original colors}
  \vspace{6pt}
  \failureTriplet{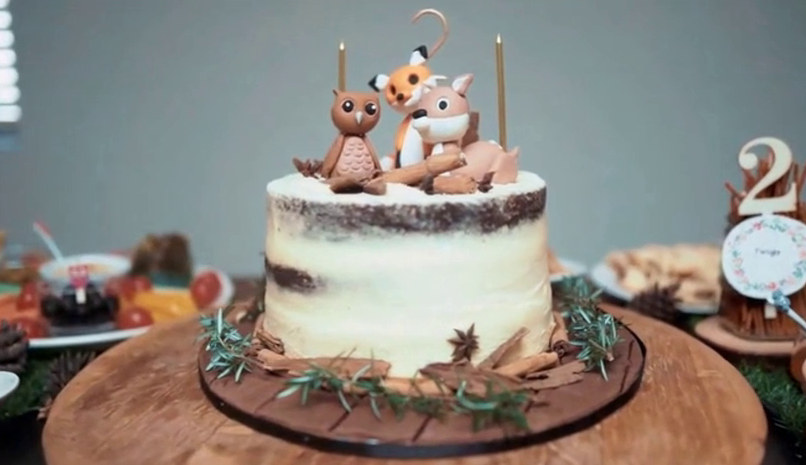}{(g) A stand appears under the lifted cake}
\end{minipage}\hfill
\begin{minipage}[t]{.487\linewidth}
  \centering\failureColumns
  \failureTriplet{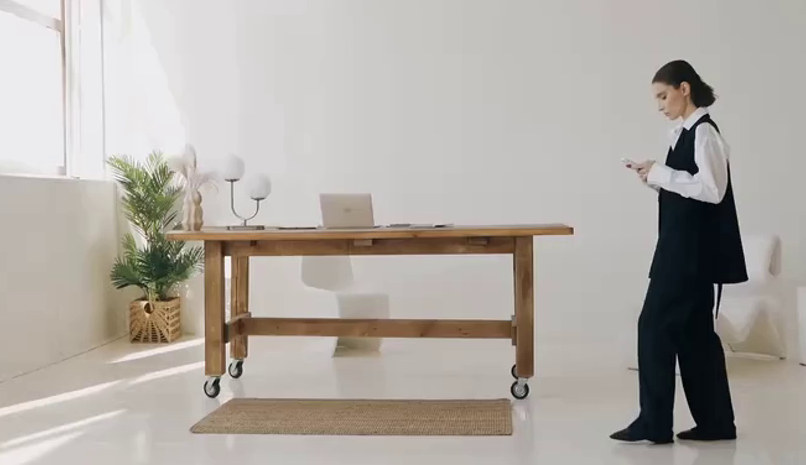}{(b) Part of the walker remains at the old position}
  \vspace{6pt}
  \failureTriplet{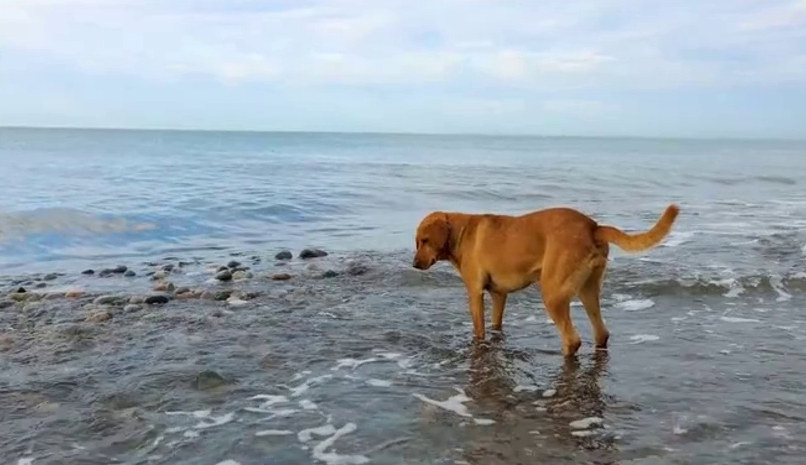}{(d) The inserted dog loses its hindquarters}
  \vspace{6pt}
  \failureTriplet{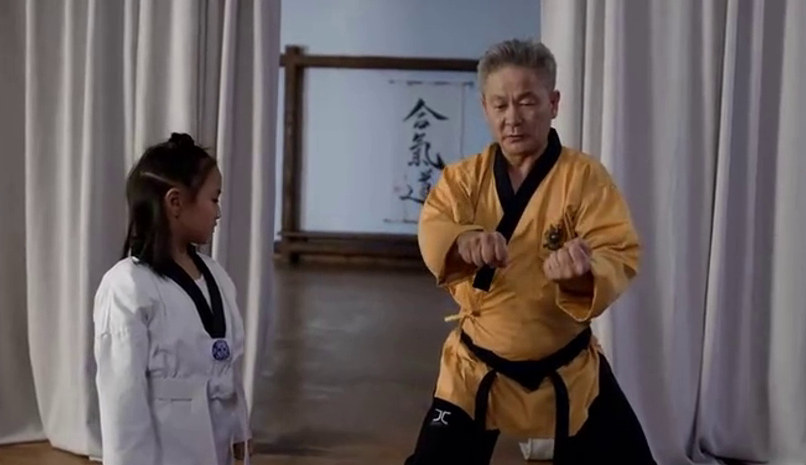}{(f) The student's white uniform turns yellow}
  \vspace{6pt}
  \failureTriplet{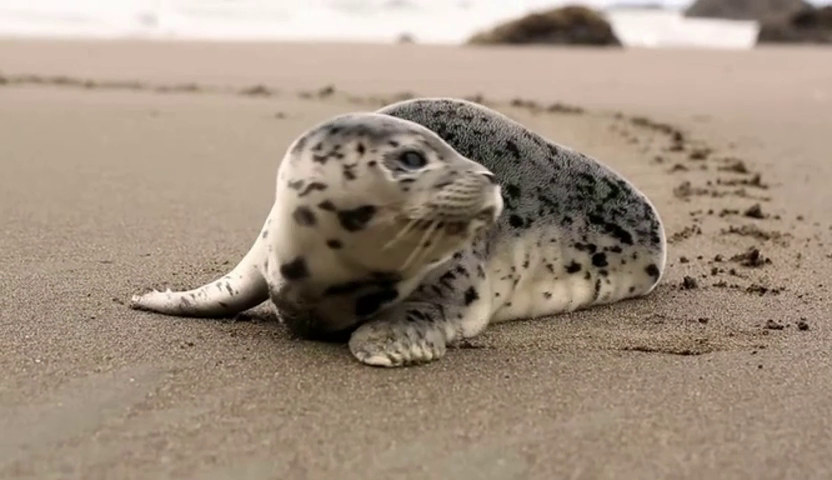}{(h) The view of the seal shifts toward the source angle}
\end{minipage}
\caption{\textbf{Failure cases in object editing (a--g) and viewpoint control (h).} Each triplet shows the captured frame, the requested change in the Gaussian proxy, and the refined output, from left to right. A moved object can reappear at its old position, a recolored object can regain its original colors, and a new view can drift toward the captured angle.}
\label{fig:failure-cases}
\end{minipage}\par
\endgroup

\smallskip
\paragraph{Edited geometry and object persistence.}
Large edits can put the proxy in conflict with scene tokens and references that still describe the captured scene. In (b), the residual appears in the opening block, before the refiner has any generated history. Training on proxy edits paired with corresponding target videos could help the refiner preserve the new shape, position, and extent of an edited object.

\paragraph{Appearance and edit intent.}
Recoloring the puppets calls for a change of appearance (e), whereas swapping the two people calls for preserving each person's clothing (f). Paired edit examples could teach this distinction. For the cake (g), a text instruction could specify that it should float with empty space beneath it.

\paragraph{Viewpoint fidelity.}
The seal example (h) shows a change in apparent shape and orientation where the proxy gives incomplete coverage. Learning a persistent completion in scene coordinates from same-time multiview targets could improve viewpoint fidelity.

\twocolumn
\setcounter{equation}{0}
\renewcommand{\theequation}{\Alph{section}\arabic{equation}}
\renewcommand{\theHequation}{appendix.\Alph{section}.\arabic{equation}}
\section{Implementation and Training}
\label{sec:method-supp}

\subsection{Scene Encoding and Gaussian Construction}
\label{sec:supp-builder}
We resize source images to $280\times490$ pixels and run the LoopViM scene builder for 24 recurrent iterations. Working memory is initialized once after the first local update, using patch features sampled across all source views and copies of camera/register features. Both dense and memory states then evolve through recurrent Gather/Broadcast updates. The geometry heads read the final visual features $X$; the final working-memory tokens used by the refiner are denoted by $\mathcal M$, excluding auxiliary camera/register tokens.

Let $X_r$ and $M_r$ denote the visual features and shared working memory at iteration $r$. Reconstruction jointly updates both states:
\begin{equation}
 (X_{r+1},M_{r+1})=\mathcal F_\phi(X_r,M_r;r).
 \label{eq:memory-exchange}
\end{equation}
The update $\mathcal F_\phi$ is conditioned on iteration $r$.

For the update from iteration $r-1$ to $r$ in Eq.~\ref{eq:memory-exchange}, the model first refines visual features locally within each view, giving $\bar X_r$. Cross-view exchange then uses the following attention weights for one head:
\begin{equation}
 \begin{split}
 \alpha_r&=\operatorname{softmax}\!\left(\frac{Q(M_{r-1})K(\bar X_r)^\top}{\sqrt{d_h}}\right),\\
 \beta_{i,r}&=\operatorname{softmax}\!\left(\frac{Q(\bar X_{i,r})K(M_{r-1})^\top}{\sqrt{d_h}}\right).
 \end{split}
 \label{eq:supp-memory-weights}
\end{equation}
Memory gathers evidence as $G_r=\alpha_r V(\bar X_r)$, and view $i$ receives $B_{i,r}=\beta_{i,r}G_r$. The query and key projections are shared across visual and memory tokens. Output projections, residual connections, and MLPs integrate the gathered evidence into memory and the broadcast messages into the visual state. Broadcast uses the newly gathered values with incoming memory keys. Normalization and head concatenation are omitted from the notation.

For $N$ source observations, the builder outputs $64N$ scene tokens of dimension 768, stored as $[N,64,768]$ before flattening. Tokens exchange information globally across views. Their inputs exclude additional tracking frames and generated history.

We sample the source depth map at a one-pixel stride ($\delta=1$) and use a scale multiplier $\kappa=1$ in Eq.~\ref{eq:gaussian-construction}. The two in-plane scales therefore match the pixel size at its predicted depth. We discard invalid depths and depths at or below $0.01$. We also filter out pixels where the depth range in a $3\times3$ neighborhood exceeds $3\%$ of the center depth and local surface normals differ by more than $5^\circ$. Each retained pixel contributes one Gaussian with opacity $0.5$ and the pixel's color in linear RGB. Its third scale is $s_z=\sqrt{s_xs_y}$, and its orientation follows the source camera rotation. Each Gaussian retains its correspondence to the source frame and pixel when the views are combined.

\subsection{Replay State and Context}
\label{sec:supp-replay}
Time control selects recorded moments without interpolating new motion. Training and quantitative evaluation on dynamic scenes use all Gaussians from the selected source frame. The interactive viewer can also fuse static regions across frames and render them with the dynamic Gaussians at the selected time. Fusion requires source-region masks and can introduce alignment errors.

We use SAM~\cite{method_sam2} only for visualization. Masks on the source images identify the Gaussian groups to edit. We evaluate NanoRelive without SAM in all experiments. Compact scene tokens continue to describe the original observations after an edit.

Local references follow the input task. We reuse the input image for single-image tasks and match references to source time for video. For each multi-view block, we rank source views by their total coverage of the target views and select the top three. The autoencoder encodes the proxy and references. Each block uses the previous latent block as history. History is empty at the start and after a reset.

\subsection{Refiner Adaptation and Optimization}
\label{sec:supp-refiner}
A small MLP maps the compact scene tokens to the transformer width. The independent scene token branch shares the pretrained query projection, initializes its separate key and value projections from the effective pretrained weights, and uses a zero-initialized output projection. Its response is added to the native cross-attention output before the residual update, while the visual self-attention pathway is preserved. The softmax in Eq.~\ref{eq:memory-attention} is taken over scene tokens alone.
 Scene token attention is bypassed during native context prefill. At replay time, the fixed scene tokens permit caching their projected keys and values.

One-step adaptation predicts the clean latent from random noise at the native initial timestep $\tau_{\max}=1000$. The rendered-proxy block is formed by applying Eq.~\ref{eq:proxy-render} at each frame's selected source time and camera. Its encoded latents and the mask $O_k$ enter as conditions. The mask is derived by thresholding the accumulated opacity maps $A$ at $10^{-4}$, mapping covered and uncovered pixels to $+1$ and $-1$, and applying the native mask packing or resampling for the generation block.
 Training uses image supervision without a teacher model. Each block uses one denoising step. Synthesis also includes context prefill and autoencoder encoding and decoding.

We jointly train the full scene builder, generator, and all 30 scene token branches without LoRA. We freeze the TAE. Peak learning rates are $10^{-7}$ for the image encoder and $10^{-6}$ for all other trainable parameters. We use AdamW with zero weight decay, $(\beta_1,\beta_2)=(0.9,0.999)$ and $\epsilon=10^{-8}$. We clip the global gradient norm to 1. We warm up linearly for 600 updates, then decay each rate to 10\% of its peak on a cosine schedule.

\newpage
We train on 16 NVIDIA H100 GPUs (80~GB each). Each GPU accumulates gradients over two single-sample microbatches for a global batch of 32. The 12,000 updates take about 60 hours, excluding checkpointing and evaluation. We use FP32 for trainable weights and optimizer states, BF16 autocast for the generator, and FP16 for the frozen TAE.

Each training target matches the requested camera and source time. Training includes no paired examples of object edits. Generated history is detached at block boundaries; the shared source representation retains its gradient paths across blocks. A fixed cached text condition and the native text cross-attention branch are retained. The fixed text condition is omitted from Eq.~\ref{eq:one-step}.

\subsection{Objectives and Gradient Paths}
\label{sec:supp-objectives}
We compute $\mathcal L_{\rm image}$ by weighting each block's mean loss by its share of valid target frames. For a 21-frame sequence, the first block receives weight $9/21$ and the second $12/21$, so each frame contributes equally. We add $\mathcal L_{\rm geo}$ once per sample when processing the final block.

For a predicted target image $\widehat I$ and its ground truth $I$, the image objective is
\begin{equation}
 \begin{split}
 \mathcal L_{\rm image}={}&\mathcal L_{\rm LPIPS}+\mathcal L_{\rm DISTS}
 +\lambda_{\rm pix}\|\widehat I-I\|_1\\
 &+\lambda_{\rm coarse}\|\mathcal A(\widehat I)-\mathcal A(I)\|_1,
 \end{split}
 \label{eq:supp-image-loss}
\end{equation}
where LPIPS~\cite{method_lpips} and DISTS~\cite{method_dists} provide perceptual supervision, and $\mathcal A$ is spatial average pooling. Pixel losses are averaged over supervised elements.
We use $16\times16$ average pooling at $480\times832$ resolution, with $\lambda_{\rm pix}=0.05$, $\lambda_{\rm coarse}=0.5$, and $\lambda_{\rm geo}=1$.

The native geometry objective combines four terms:
\begin{equation}
 \mathcal L_{\rm geo}=\mathcal L_{\rm point}+\mathcal L_{\rm depth}
 +\mathcal L_{\rm ray}+\mathcal L_{\rm camera}.
 \label{eq:supp-geometry-loss}
\end{equation}
All four terms have unit outer weights. Point and depth regression use the reconstruction model's confidence-weighted losses, with an edge term for depth. Ray supervision constrains world-space ray directions and origins; camera supervision constrains pose and intrinsics. Scene-scale normalization is applied to the relevant geometric quantities using valid source geometry.

The image objective backpropagates through both scene tokens and the differentiable rendering path. In the latter, gradients reach predicted depth and the shared reconstruction trunk; camera fitting, coordinate-scale alignment, and discrete validity decisions are held fixed. Geometric supervision directly constrains the source geometry heads.
 Gaussian rendering receives supervision through its contribution to the refined image, without an additional raw-Gaussian RGB reconstruction loss.

\newpage
\subsection{Datasets and Sampling}
\label{sec:train-data}
We train on 11 static and four dynamic datasets. We define our own scene-level splits and provide the scene IDs with the code. Our 384,000 training samples cover 20,570 of the 20,604 training scene groups in Table~\ref{tab:datasets}.

\medskip
\noindent\begin{minipage}{\columnwidth}
\captionsetup{type=table,hypcap=false,font=small,skip=5pt,justification=raggedright,singlelinecheck=false}
\caption{\textbf{Dataset splits and sampling weights.} Train, Dev., and Test count scene groups. We normalize weights separately for each training task. OmniWorld and SAIL-VOS 3D supply eight observed-view reconstruction cases for checkpoint selection.}
\label{tab:datasets}
\centering\small
\setlength{\tabcolsep}{2.4pt}
\renewcommand{\arraystretch}{1.0}
\begin{tabular*}{\linewidth}{@{\extracolsep{\fill}}lrrrr@{}}
\toprule
Dataset & Train & Dev. & Test & Weight \\
\midrule
\multicolumn{5}{@{}l}{\textit{Static scenes}}\\
ARKitScenes & 3,307 & 20 & 5 & 5 \\
BlendedMVS & 426 & 12 & 5 & 4 \\
CO3Dv2 & 2,476 & 13 & 5 & 7 \\
DL3DV-10K & 9,158 & 377 & 15 & 22 \\
Hypersim & 25 & 7 & 5 & 7 \\
MapFree & 440 & 10 & 5 & 3 \\
MVS-Synth & 102 & 6 & 5 & 2 \\
ScanNet v2 & 632 & 30 & 5 & 10 \\
ScanNet++ v2 & 874 & 13 & 5 & 8 \\
UnrealStereo4K & 6 & 1 & 2 & 1 \\
WildRGB-D & 1,868 & 16 & 5 & 6 \\
\addlinespace[2.5pt]
\multicolumn{5}{@{}l}{\textit{Dynamic scenes}}\\
DynamicReplica & 475 & 10 & 10 & 10 \\
ParallelDomain4D & 783 & 13 & 10 & 7 \\
Spring & 30 & 1 & 2 & 1 \\
Virtual KITTI 2 & 2 & 1 & 1 & 2 \\
\addlinespace[2.5pt]
\multicolumn{5}{@{}l}{\textit{Development only}}\\
OmniWorld & --- & 1 & --- & --- \\
SAIL-VOS 3D & --- & 7 & --- & --- \\
\addlinespace[2.5pt]
\multicolumn{5}{@{}l}{\textit{Out-of-domain tests}}\\
Mip-NeRF 360 & --- & --- & 9 & --- \\
DyCheck & --- & --- & 5 & --- \\
\midrule
\textbf{Total} & \textbf{20,604} & \textbf{538} & \textbf{99} & ---\\
\bottomrule
\end{tabular*}
\end{minipage}\par

\paragraph{Training samples.}
Each five-update cycle uses two video batches, two four-view batches, and one single-image batch. We sample a dataset by weight, then a scene uniformly within it. Static inputs exclude target views. We train on one or four static views and test on one, four, eight, or sixteen. Two synchronized cameras supply the source and target videos.

For single-target tasks, we repeat the target for nine frames. Continuous sequences use 21 target views. Every fourth cycle, we extend continuous static sequences to 93 frames by revisiting the same 21 views.

\paragraph{Checkpoint selection.}
Every 1,000 updates, we score raw weights on 1,043 requests from 538 development groups. We average LPIPS-VGG over frames within each request, then requests within each group, then groups. We select the checkpoint with the lowest mean (update 12,000).

\clearpage
\makeatletter
\renewcommand{\paragraph}{\@startsection{paragraph}{4}{\z@}%
  {8pt plus 1pt minus 1pt}{-1em}{\normalfont\normalsize\bfseries}}
\makeatother
\section{Evaluation Protocol}
\label{sec:experimental-details}

\paragraph{Capability comparison.}
Table~\ref{tab:replay-capabilities} treats captured frame sets as real video, and Open Source refers to the inference implementation. Full context aggregates appearance across observations. Real time refers to final visual feedback after scene preparation. The full-pipeline memory criterion uses the peak across sequential stages and sums concurrent GPU footprints. Values come from reports or implementation-based estimates.

\subsection{Evaluation Data and Scoring}
\label{sec:scoring-details}
\paragraph{Scene composition and split.}
We evaluate on 99 held-out scenes (Table~\ref{tab:datasets}). Of these, 85 are in-domain (ID) scenes from the 15 training datasets. The 14 out-of-domain (OOD) scenes come from Mip-NeRF 360 and DyCheck. Overlap with upstream pretraining is unknown.

\paragraph{Targets and coordinate registration.}
We use the first 1, 4, 8, or 16 views of each static scene's fixed source list, keeping targets unchanged. For each input count, 25 scenes have three independent targets each, while the nine Mip-NeRF 360 scenes and CO3D wineglass each have 21. Each independent target resets history and TAE state. The other 36 static scenes have 21 ordered targets along potentially irregular paths. The 28 dynamic scenes pair 21 source and target frames at matching times. DyCheck keeps the target camera fixed. This yields 312 input configurations and 4,752 scored targets.

Models receive the frozen source RGB observations and requested target cameras. Source-side reference geometry establishes a common coordinate frame and scale for view synthesis; target RGB and depth are never used for alignment or conditioning. We retain each method's native image preprocessing and transform camera intrinsics consistently. This registration is separate from the normalization used to score reconstructed geometry.

\paragraph{Geometry references.}
On each native prediction grid, we resize reference depth by nearest neighbor and adjust intrinsics. We mask invalid references without filtering by predicted confidence. In the first source camera frame, we normalize predicted and reference points separately by mean distance. Mip-NeRF 360 provides sparse COLMAP points. Other datasets supply depth maps, some estimated. We report AbsRel in percent and normalized ATE in units of $10^{-3}$.

\paragraph{Score aggregation.}
We average targets within each scene and source count, then scenes within each dataset. Datasets are equally weighted within each domain, and ID and OOD each receive half the weight. The appendix curves retain a fixed source count. The main tables average the four static input counts, then weight static and dynamic results equally. Pose metrics in the tables and composite scores use only multi-view inputs. We rank means before rounding.

\paragraph{Geometric metric definitions.}
We use the MapAnything evaluation implementation~\cite{eval_mapanything} for all geometry methods. For a reference value $x$ and prediction $\hat x$, AbsRel averages $\|\hat x-x\|_2/\|x\|_2$ over valid pixels. Here $x$ is a three-dimensional point for pointmaps and a scalar for depth. The inlier test is $\max(\|\hat x\|_2/\|x\|_2,\|x\|_2/\|\hat x\|_2)<1.03$. Thus pointmap AbsRel measures displacement, whereas its inlier rate tests the radial distance from the first camera. Pixel means are computed separately for each source view and then averaged over the input views. This distinction helps explain why a method can have lower AbsRel but a lower inlier rate.

ATE is the mean Euclidean error of camera centers after rigid trajectory alignment in the normalized coordinate system. Pose AUC uses every unordered camera pair: its error is the larger of the relative rotation error and translation-direction error, in degrees. Following the implementation, we form a histogram with one-degree bins from $0^\circ$ to $5^\circ$, divide by the total number of pairs, and average its five cumulative sums. The result is multiplied by 100. We score static geometry on the input views, so each additional view also enters the evaluation.

\paragraph{Image metrics.}
We score the full RGB image at each target in FP32 with TF32 disabled. PSNR uses the mean squared error over pixels and channels in $[0,1]$, floored at $10^{-12}$. SSIM uses an $11\times 11$ Gaussian window with standard deviation 1.5 and data range 1. LPIPS uses VGG~\cite{method_lpips}, and DISTS uses the authors' implementation and published weights~\cite{method_dists}. We use the same scoring for Gaussian renders and synthesized views.

\paragraph{Composite scores.}
\label{sec:composite-scores}
Figure~\ref{fig:overall-quality-compute} summarizes geometry with
\begin{equation}
Q_g=\frac{100r_p+100r_d+A_5+f(e_p)+f(e_d)+f(e_a)}{6},
\end{equation}
where $f(e)=100/(1+e)$, $r_p,r_d$ are pointmap and depth inlier fractions, $A_5$ is pose AUC at $5^\circ$ on a 0--100 scale, and $e_p,e_d,e_a$ are pointmap AbsRel, depth AbsRel, and normalized ATE in their original units. The table's percentage and $10^{-3}$ display factors are not applied in this formula. Gaussian rendering and novel-view synthesis use
\begin{equation}
E=\left(10^{-P/10}\sqrt{1-S}\,L\,D\right)^{1/4},
\qquad Q_i=\frac{100}{1+E},
\end{equation}
where $P,S,L,D$ denote PSNR, SSIM, LPIPS-VGG, and DISTS. Metrics are first aggregated within each scene type using the weights above. Composite scores are then computed separately for static and dynamic scenes and averaged equally. These fixed transformations do not depend on the best or worst compared method. They are summary indices rather than accuracy percentages; scores are compared within each stage, with the individual metrics retained in the tables.

\clearpage
\makeatletter
\renewcommand{\paragraph}{\@startsection{paragraph}{4}{\z@}%
  {13pt plus 1pt minus 1pt}{-1em}{\normalfont\normalsize\bfseries}}
\makeatother
\subsection{Inference and Computation}
\label{sec:inference-details}
\label{sec:evaluation-protocol-expanded}
\paragraph{NanoRelive configuration.}
The three evaluations use the 12,000-update raw-weight checkpoint described in Appendix~\ref{sec:train-data}, with a frozen TAE and a DiT compiled using torch.compile in max-autotune mode. Dynamic evaluation renders the complete Gaussian set of the selected source frame. A 21-frame output consists of a nine-frame opening followed by 12 frames with carried history and TAE state. Independent requests score the ninth frame of the opening. The benchmark manifest fixes source order, targets, and seeds. We reuse caches for identical sources and weights.

\paragraph{Baseline configurations.}
InSpatio 1 and 1.5 use their released four-step samplers with compiled DiTs. Version 1 uses the official whole-video TAE with FP16 encoding and decoding; version 1.5 retains its native Wan-VAE and streaming encoding. For static inputs, version 1 assigns a selected source image to each target in source order; version 1.5 retains its source-fusion and coverage-based reference selection. For 8 and 16 static sources, we extend its four-source reference-selection rule to the full source set: rank all sources by coverage, select the top three, and retain the same assignment rule. Source projection and fusion retain the released implementation. Native temporal smoothing is retained for video inputs and disabled for unordered static source sets. NeoVerse uses its native reconstruction and four-step video generator with the Wan autoencoder. LagerNVS uses the released general-512 model and native VGGT encoder, with source pose and ray-conditioning channels disabled. Its target rays follow the method's native coordinate normalization. Vista4D uses Pi3X reconstruction and SAM3 tracking with its native video generator and VAE, 50 denoising steps, and classifier-free guidance at scale 5.0.

AnySplat and WorldMirror 2.0 are applied to each dynamic frame independently for Gaussian evaluation, as is LagerNVS for view synthesis. These methods therefore use one source image per call, not a jointly encoded 21-frame video. Their 21 outputs are first combined into one scene result. Static source features are reused only where supported by the method. These adaptations are part of the reported comparison, including its computation counts.

\paragraph{FLOP workloads and operator counts.}
We count two FLOPs per multiply--accumulate in matrix multiplication, convolution, and attention (QK and AV). Geometry counts through the prediction heads at native resolution and averages workloads with 2, 4, 8, 16, 24, 32, 50, and 100 inputs. Gaussian rendering and novel-view synthesis count the work required by a $480\times832$, 21-output request, divided by 21 and weighted as in the benchmark. Source preparation is amortized when reused. Framewise dynamic methods incur all 21 source encodings.

\newpage
Gaussian counts include scene construction and any learned Gaussian heads. Synthesis counts include conditioning, context prefill, all denoising passes, and native image codecs, including any extra frames the pipeline generates. Vista4D includes Pi3X, data-dependent SAM3 tracking, and both guidance passes. NanoRelive reuses its cached text embedding and counts the generator's text projections. Other text encoders are counted when invoked online. We exclude elementwise operations, rasterization, sorting, alpha blending, geometric post-processing, offline captions, model loading, registration, I/O, and scoring.

\vspace{15pt}
\subsection{Runtime Measurements}
\label{sec:runtime-details}
\paragraph{Matched H100 subset.}
The H100 comparison uses 33 fixed scenes from all 17 datasets: 24 static (nine sequential and 15 independent) and nine dynamic. Scene selection is fixed before scoring or timing. We select two scenes per dataset, except Virtual KITTI 2, which contributes one. Static scenes use all four source counts. Each configuration requests one independent target or a 21-frame sequence, for 105 configurations per method.

\paragraph{Timing.}
We use a single H100 80GB at 700 W with two CPU threads. We warm each execution shape, then take the median of three runs with freshly rebuilt source state. If the longest valid initial run exceeds the shortest by more than 10\%, we take two further measurements and use the median of five. Timing includes required source-side computation. It excludes model loading, compilation, graph capture, I/O, export, scoring, network transfer, and display. Geometry ends at GPU-ready predictions, Gaussian rendering at raw CPU RGB, and novel-view synthesis at final CPU RGB. Each stage keeps its required modules resident.

\paragraph{Aggregation and memory.}
For task $i$ with median runtime $t_i$ and $n_i$ generated RGB frames, throughput is $1/\sum_i w_i(t_i/n_i)$. A sequence generates 21 frames. An independent request generates nine frames conditioned on the same target in the video generators, while LagerNVS directly renders one. End-to-end time includes source preparation. Rendering time starts after preparation and includes the opening block, decoding, and CPU delivery. First-target latency measures when the first requested RGB target is ready.

We weight ID and OOD, the four static input counts, and static and dynamic tasks equally. Within each domain, datasets carry equal weight and mixed static datasets retain their scene-mode proportions. The efficiency figures report the maximum task peak GPU allocation within each group and across repeats. The first-target axis in Fig.~\ref{fig:static-efficiency} omits \mbox{10--240~s}.

\end{document}